\documentclass[11pt]{article}
\usepackage[preprint]{acl}
\usepackage{times}
\usepackage{latexsym}
\usepackage[T1]{fontenc}
\usepackage{iftex}
\ifPDFTeX
  \pdfoutput=1
  \usepackage[utf8]{inputenc}
\fi
\usepackage{microtype}
\usepackage{inconsolata}

\usepackage{amsmath,amssymb}
\usepackage{graphicx,booktabs,colortbl}

\definecolor{revision}{RGB}{0,0,0}
\newcommand{\rev}[1]{{\color{revision}#1}}
\definecolor{oursrow}{HTML}{EAF5F2}
\definecolor{grouprow}{HTML}{F2F2F2}

\newcommand{\ours}{\textsc{HeadStart}}
\newcommand{\Oset}{\mathcal{O}}
\newcommand{\x}{$\times$}
\newcommand{\our}{\rowcolor{oursrow}}
\newcommand{\grp}[2]{\rowcolor{grouprow}\multicolumn{#1}{l}{\textbf{#2}}\\}
\newcommand{\na}{---}
\newcommand{\pp}{\,pp}
\newcommand{\cmark}[1]{%
  {\fontencoding{OMS}\fontfamily{cmsy}\selectfont\textcircled{\normalfont\scriptsize #1}}}

\title{HeadStart: Verifier-Guided Parallel Drafting\\for Speculative Decoding}
\author{Disha Maheshwari \qquad Yong Liu \qquad Yingyan (Celine) Lin\\Georgia Institute of Technology}

\makeatletter
\ifacl@anonymize
  \newcommand{\codeavailability}{}
\else
  \newcommand{\codeavailability}{ Code is available \href{https://github.com/disha101003/headstart}{\underline{here}}.}
\fi
\makeatother

\begin{document}
\raggedbottom
\hypersetup{allcolors=black}
\maketitle

\begin{abstract}
\rev{In speculative decoding with a block drafter, the next draft typically waits for the verifier to finish checking the current block. \ours{} overlaps drafting and verification by using intermediate verifier states to predict where the accepted prefix ends and which token follows it. A low-rank adapter estimates the contribution of missing late-layer features, allowing the frozen drafter to prepare multiple candidate continuations in one packed pass. The runtime can reuse a candidate when its prefix length and next token match the verifier's decision, preserving greedy outputs in our experiments. For Qwen3-8B at block size 8, the probe, bonus selector, and adapter together add 4.72M parameters, about 0.2\% of the parameters in DFlash or DSpark. In our measurements, drafting accounts for 12--15\% of sequential cycle time. Fully hiding this cost would yield a 1.14--1.18\x{} speedup at fixed verifier latency and acceptance length. Across seven drafter--verifier configurations and seven benchmarks, \ours{} achieves mean end-to-end speedups over sequential drafting of 1.09\x{} on one H200 (1.04--1.11\x{}) and 1.12\x{} on two H200s (1.08--1.14\x{}). Relative to sequential drafting, the corresponding gains in autoregressive-normalized speedup reach 61 and 75 percentage points, respectively.}\codeavailability
\end{abstract}

\section{Introduction}
\begin{figure*}[!t]
\centering
\includegraphics[width=.84\linewidth]{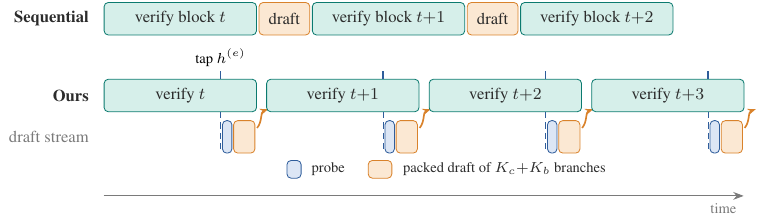}
\caption{\textbf{Sequential and overlapped block drafting.} In sequential execution (top), drafting starts after verification ends. In \ours{} (bottom), the probe (blue) ranks outcomes using the intermediate verifier state $h^{(e)}$. The drafter prepares several continuations in one packed pass (orange). In the example shown, a matching draft is ready when verification ends.}
\label{fig:timeline}
\end{figure*}

In speculative decoding, a small drafter proposes several tokens that the target model (the verifier) checks in one pass \citep{leviathan}. Block drafters such as DFlash and DSpark parallelize computation within each block \citep{dflash,dspark}. Across blocks, however, the drafter typically waits for verification to finish (Figure~\ref{fig:timeline}, top). It needs to know how many proposals the verifier accepts and which token follows them. It also needs features of the accepted prefix that become available only late in verification.

To overlap drafting and verification, prior work prepares continuations for likely outcomes \citep{ssd}. JetSpec++ \citep{jetspec} forecasts verifier states with an adapter that has 2.32 billion trainable parameters for Qwen3-8B (Appendix~\ref{app:overhead}). DPara fine-tunes the drafter backbone to prepare representations for every possible acceptance boundary \citep{dpara}. \emph{Can we use information the verifier already computes to start the next draft early without fine-tuning the drafter?}

Our key observation is that the verifier can guide the next draft before it finishes checking the current block. We use intermediate verifier states to predict how many proposals the verifier will accept and which token will follow them. We also estimate the contribution of missing late-layer features to the drafter's context. To evaluate outcome prediction, we rank the same candidate corrections with and without verifier guidance. A first rejection is covered if one of the top eight candidates matches both its position and the replacement token. Across seven configurations on GSM8K and HumanEval, mean coverage rises from 75.7\% with drafter confidence alone to 85.9\% with verifier guidance (Section~\ref{sec:proberesults}).

Higher coverage does not always translate into faster decoding. Waiting for deeper verifier layers can improve predictions but leaves less time to prepare the next draft. Preparing more candidates increases the chance of a match, yet the extra work can slow verification on a shared GPU. The time saved therefore depends on when drafting starts and how many continuations the drafter prepares.

We introduce \ours{}, a framework that lets a frozen block drafter prepare several continuations in a single pass during verification (Figure~\ref{fig:timeline}, bottom). Each candidate corresponds to a possible accepted prefix and the token that follows it. When verification ends, \ours{} reuses a matching draft if it is ready and its context is valid. Otherwise, it generates a fresh draft. The verifier retains control over every emitted token.

We evaluate seven configurations of Qwen3-4B, 8B, and 14B with DFlash and DSpark across seven benchmarks. Compared with sequential drafting using the same verifier, drafter, and block size, \ours{} achieves mean end-to-end speedups of 1.09\x{} on one H200 and 1.12\x{} on two H200s (Section~\ref{sec:overall}). Under greedy decoding, outputs match the sequential baseline token for token in these experiments. In a separate comparison on one H100 with Qwen3-8B, \ours{} achieves 1.60--1.63\x{} the decode throughput of JetSpec++ on GSM8K and HumanEval. We use block size 8 and 12 branches for \ours{} and block size 16 with a four-branch cap for JetSpec++ (Section~\ref{sec:jetspec}).

Our contributions are threefold.
\begin{itemize}
\item \textbf{Verifier-guided outcome prediction.} Our probe ranks possible positions of the first rejection jointly with their correction tokens. A separate selector proposes bonus tokens for fully accepted blocks.
\item \textbf{Early context estimation.} A low-rank adapter estimates the missing late-layer contribution while the drafter backbone and its context projections stay frozen. For Qwen3-8B at block size 8, the probe, bonus selector, and adapter add 4.72M parameters, about 0.2\% of either drafter (Table~\ref{tab:params}).
\item \textbf{Concurrent drafting and verification.} Our runtime processes all candidates in one packed pass, isolating each branch from the others while the verifier runs. On one H200, \ours{} reuses a prepared draft in 83\% of cycles on average at the selected budgets. With a fixed budget of eight correction and four bonus branches, mean acceptance length falls by 0.7\% relative to sequential drafting (Appendix~\ref{app:delta-tau}).
\end{itemize}

\section{Preliminaries and Related Work}\label{sec:related}\label{sec:prelim}
\paragraph{Speculative decoding.}
Blockwise decoding retains the longest prefix confirmed by the target model \citep{stern}. Speculative sampling preserves the target distribution through acceptance and correction rules \citep{leviathan,chen}. \citet{sunblock} verify a sampled block jointly, and \citet{disco} adapt the number of tokens proposed per round. Prior work improves draft quality through distillation and adaptation \citep{distillspec,onlinesd}, verifies multiple continuations at once \citep{specinfer,spectr,sequoia}, and derives proposals from auxiliary heads or target features \citep{medusa,hydra,eagle,eagle2,eagle3}, target layers \citep{draftverify,layerskip,kangaroo} or past tokens \citep{rest,lookahead}. See \citet{survey} for a review.
\begin{itemize}
\item \textbf{Block drafters.} A parallel block drafter takes a verified token, called the anchor $a_t$, followed by $B-1$ masks. It predicts the masked tokens in parallel using features of the confirmed prefix from several verifier layers. DFlash \citep{dflash} and DSpark \citep{dspark} both use five transformer layers. DSpark adds confidence-aware drafting and a Markov head that conditions token selection on the preceding token.
\item \textbf{Block verification.} Let $x_t$ denote the confirmed prefix before $a_t$ and $d_t=(d_{t,1},\ldots,d_{t,B-1})$ the proposed tokens. The verifier processes $[a_t,d_t]$ and returns $o_t=(r_t,v_t)$. Under greedy decoding, $r_t\in\{0,\ldots,B-1\}$ counts consecutive proposals accepted from the start of the block. The next anchor $v_t$ replaces the first rejected token or supplies a bonus token if $r_t=B-1$. The next prefix is $x_{t+1}=[x_t,a_t,d_{t,1},\ldots,d_{t,r_t}]$. Sequential drafting waits for both $o_t$ and the verifier features of the newly confirmed tokens.
\end{itemize}

\paragraph{Concurrent execution with autoregressive drafters.}
PEARL continues drafting during verification, while SpecBranch prepares alternatives for possible rejections \citep{pearl,specbranch}. Speculative Speculative Decoding (SSD), implemented in Saguaro, uses draft probabilities and a geometrically decreasing branch count to allocate a fixed budget across outcomes \citep{ssd}. Saguaro also reweights draft probabilities to increase cache reuse at the cost of a lower acceptance rate. A backup speculator runs on a cache miss.

\paragraph{Concurrent execution with block drafters.}
JetSpec++ uses a learned adapter to forecast target hidden states and populates a cache of candidate drafts through context refresh and Jacobi self-refinement \citep{jetspec}. Its optimized configuration places the drafter and verifier on separate GPUs (Appendix~\ref{app:overhead}). DPara fine-tunes DSpark to prepare representations for every acceptance boundary, then conditions on the verified token through an autoregressive head \citep{dpara}. For Qwen3-8B at block size 8, DPara reports a drop in mean acceptance length from 5.36 tokens with sequential DSpark to 4.43 tokens.

\paragraph{Intermediate representations and early-exit inference.}
Probes reveal information encoded in intermediate representations \citep{alain}. The tuned lens learns a layer-specific affine map to decode token predictions from intermediate states \citep{tunedlens}. Early-exit methods use this information to stop inference early \citep{deebert,calm}. In \ours{}, the verifier completes every layer and makes the final token decisions while the drafter prepares candidate continuations.

\section{Method}\label{sec:method}
The next draft depends on both the verification outcome $o_t$ and the verifier features of the newly confirmed tokens (Section~\ref{sec:prelim}). The outcome probe and bonus selector use intermediate verifier states to predict the accepted prefix length $r_t$ and the next token $v_t$. The early-context adapter estimates the missing late-layer contribution to the drafter's context. The frozen drafter can then prepare several continuations in one packed pass during verification. The runtime reuses one only if its predicted outcome matches the verifier's decision.

\begin{figure*}[!t]
\centering
\includegraphics[width=.93\linewidth]{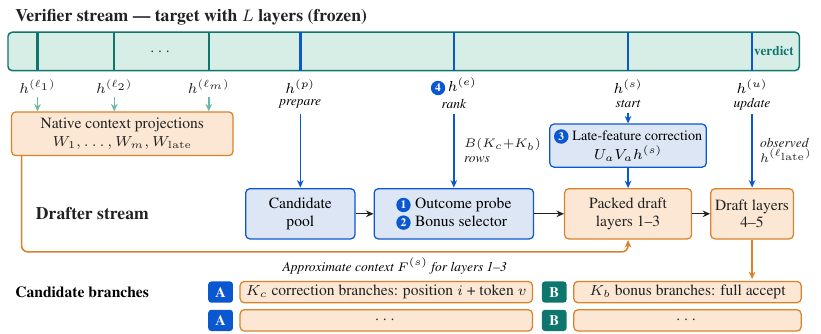}
\caption{\textbf{Preparing the next draft during verification.} Green denotes the frozen verifier and orange the native drafter, including its context projections. Blue marks the additions in \ours{}: the \cmark{1}~outcome probe, \cmark{2}~bonus selector, \cmark{3}~correction for the missing late feature and \cmark{4}~layer schedule. The illustrated schedule updates the context before the last two drafter layers. Each branch represents a possible next block.}
\label{fig:architecture}
\end{figure*}

Figure~\ref{fig:architecture} shows how verifier progress determines when drafting can begin. At layer $p$, the runtime prepares candidate tokens from the current proposal. At layer $e$, the runtime ranks candidate outcomes. At layer $s$, it starts the packed draft with the features available so far. When the schedule includes a later update at $u$, the remaining drafter layers use the newly available context. These operations follow $p\le e\le s$, with $s<u$ when an update is used, and apply across device placements (Appendix~\ref{app:runtime}).

\subsection{Predict, Prepare, Match}\label{sec:ppm}
A verification outcome $o=(r,v)$ specifies how many proposed tokens are accepted ($r$) and which token follows them ($v$). If the first rejection is at position $i$, then $r=i-1$ and $v$ replaces the rejected token. If all $B-1$ proposals are accepted, $r=B-1$ and $v$ is the bonus token.

\paragraph{Predict.} At the ranking layer, the outcome probe and bonus selector form a candidate set $\Oset$ containing $K_c$ correction outcomes and $K_b$ bonus outcomes. We denote the fixed branch budget by $K_c{+}K_b$ (e.g., 8+4).

\paragraph{Prepare.} For each $(r,v)\in\Oset$, we retain the first $r$ proposed tokens as context and use $v$ as the anchor of the candidate block $\widehat d^{(r,v)}$. The frozen drafter processes all $B(K_c+K_b)$ rows in one packed backbone pass. Appendix~\ref{app:runtime} describes how each runtime completes token selection.

\paragraph{Match.} Let $o^*$ be the observed verification outcome and $d_{\mathrm{seq}}$ a fresh sequential draft. The next proposal is
\begin{equation}
\widehat d =
\begin{cases}
\widehat d^{(o^*)}, & o^*\in\Oset\ \text{and draft reusable},\\
d_{\mathrm{seq}}, & \text{otherwise (miss)}.
\end{cases}
\label{eq:match}
\end{equation}
A matching outcome is reusable only if its speculative context is valid and its draft is ready. Otherwise, the runtime uses the ordinary drafting path.

\subsection{Probability-Aware Outcome Probe}\label{sec:probe}
The probe answers two questions at each draft position $i$. Will the verifier accept the proposed token $d_i$ if it reaches that position? If it rejects $d_i$, which token will replace it? We first score $d_i$ and the drafter's eight highest-ranked alternatives $C_i$. For each token $v\in\{d_i\}\cup C_i$, the rank-256 scorer compares its frozen input embedding $E(v)$ with a projection of the intermediate verifier state $h_i$ immediately preceding $d_i$.
\begin{equation}
 s_i(v)=\frac{\langle UVh_i,E(v)\rangle}{\sqrt d}+b.
 \label{eq:tokenscore}
\end{equation}
Here $U\in\mathbb R^{d\times256}$, $V\in\mathbb R^{256\times d}$, $d$ is the hidden dimension, and $b$ is a scalar bias. Reading the preceding row lets the probe assess $d_i$ from the same prefix the verifier uses to predict it.

\paragraph{Acceptance and correction.} Let $q_i(v)$ denote the probability the drafter assigns to token $v$ at position $i$. To compute $c_i$, we take the log-probability of the proposed token $d_i$ and clip it from below at $-20$. We also compute the entropy of $q_i$ over the full vocabulary to measure uncertainty. We divide each of these two values by five and append the gap between the two largest token probabilities, giving
\[
 c_i=\left[\begin{array}{c}
 \max\{\log q_i(d_i),-20\}/5\\
 -\sum_v q_i(v)\log q_i(v)/5\\
 q_{i,(1)}-q_{i,(2)}
 \end{array}\right].
\]
Here $q_{i,(1)}$ and $q_{i,(2)}$ are the two largest probabilities. To estimate the acceptance probability $a_i$, the acceptance head combines $c_i$ with $h_i$ and the verifier-score margin $m_i=s_i(d_i)-\max_{v\in C_i^{(m)}}s_i(v)$, where $C_i^{(m)}$ contains the first $m$ alternatives. To estimate the correction distribution $p_i(v)$, we combine each alternative's log-probability with its verifier score and normalize over $C_i$.
\begin{align}
 a_i &= \sigma(b_0+w_m m_i+w_c^\top c_i+w_h^\top h_i),\label{eq:head}\\
 u_i(v) &= s_i(v)+\alpha_i\log q_i(v),\notag\\
 p_i(v) &= \frac{\exp(u_i(v))}{\sum_{v'\in C_i}\exp(u_i(v'))}.\label{eq:correction}
\end{align}
The learned scale $\alpha_i$ sets the weight of drafter confidence in the correction score (Appendix~\ref{app:probe}).

\paragraph{Joint ranking.}
For the verifier to first reject a proposal at position $i$, it must accept every earlier proposal and reject $d_i$. We estimate the probability of this event by multiplying the corresponding acceptance and rejection probabilities. We then multiply by the conditional probability of correction token $v$ to score the pair $(i,v)$:
\begin{equation}
\begin{aligned}
 \pi_i &= (1-a_i)\prod_{j<i}a_j,\\
 J(i,v) &= \pi_i\,p_i(v),\quad v\in C_i.
\end{aligned}
\label{eq:joint}
\end{equation}
The probe ranks all eligible pairs $(i,v)$, where $v\in C_i$, across the entire block using $J(i,v)$. As a result, one position can receive up to eight correction branches and another can receive none (Figure~\ref{fig:alloc}). The runtime selects the top $K_c$ pairs using either the probe alone or the probe with a fitted candidate selector (Appendix~\ref{app:probe}). A separate bonus selector proposes $K_b$ bonus tokens when the verifier accepts the entire block (Section~\ref{sec:bonus}).

\begin{table}[!t]
\centering
\footnotesize
\setlength{\tabcolsep}{3pt}
\begin{tabular*}{\linewidth}{@{\extracolsep{\fill}}lrr@{}}\toprule
Component & Rank & Parameters\\\midrule
Early-context adapter & 256 & 2,097,152\\
Outcome probe and head & 256 & 2,101,262\\
Bonus selector & 64 & 524,288\\\midrule
\textbf{Total} & & \textbf{4,722,702}\\\bottomrule
\end{tabular*}
\caption{\textbf{Parameters added by \ours{}} for Qwen3-8B at block size 8. The total is 0.21\% of DFlash and 0.20\% of DSpark parameters.}
\label{tab:params}
\end{table}

\paragraph{Training.}
Training uses sequential trajectories labeled by the completed verifier. We supervise agreement up to the first rejection. When the verifier's correction belongs to the candidate pool, we also train the probe to predict the correction token and rank the correct (position, token) pair among the top eight outcomes. We first fit the rank-256 scorer, then freeze it during probability-aware refinement; the verifier, drafter body and token embeddings remain frozen. The true correction is never added to the candidates. Appendix~\ref{app:probe} specifies the objective, optimization and checkpoint selection.

\subsection{Bonus Selector}\label{sec:bonus}
If the verifier accepts the entire block, the next draft starts with its bonus token. Before verification ends, we predict $K_b$ candidates for this single position. The selector applies a rank-64 residual to the final row $h$ at the tap layer.
\begin{equation}
\tilde h = h + U_b V_b h,
\end{equation}
where $V_b\in\mathbb{R}^{64\times d}$ and $U_b\in\mathbb{R}^{d\times 64}$. We apply the verifier's frozen final RMSNorm to $\tilde h$ and score only a shortlist of rows from its output matrix. Each of the top $K_b$ token IDs anchors a separate branch. The verifier still selects its token from the full vocabulary. If that token is absent from the prepared branches, the runtime drafts afresh. Appendix~\ref{app:train} describes training and shortlist selection.

\subsection{Early Context}\label{sec:context}
The native drafter combines verifier states from several layers using projections $W_k$ and $W_{\mathrm{late}}$. When drafting starts at layer $s$, the earlier states $h^{(\ell_k)}$ are available, but the late state $h^{(\ell_{\mathrm{late}})}$ is still missing. We keep the earlier projections intact. For the missing contribution, we apply $W_{\mathrm{late}}$ to $h^{(s)}$ and add a learned low-rank correction.
\begin{equation}
\begin{aligned}
 F^{(s)} = \operatorname{Norm}\!\Bigl(&\sum_k W_kh^{(\ell_k)}\\
 &+W_{\mathrm{late}}h^{(s)}+U_aV_a h^{(s)}\Bigr).
\end{aligned}
\label{eq:early}
\end{equation}
\rev{We train the adapter on pairs of verifier states from the same token and forward pass. Its target is the missing projected difference, $W_{\mathrm{late}}(h^{(\ell_{\mathrm{late}})}-h^{(s)})$ (Appendix~\ref{app:train}). For Qwen3-8B, the rank-256 adapter adds 2.10M parameters (Table~\ref{tab:params}).}

\rev{When the late state arrives in time, the final two drafter layers switch to the exact context and reuse the preceding layers' activations (Appendix~\ref{app:runtime}).}

\subsection{Branch Isolation}\label{sec:isolation}
All branches share the exact features of the committed history. A branch predicting $r$ accepted tokens may also attend to the first $r$ proposals, using the early context described in Section~\ref{sec:context}. Its attention mask excludes the rest of the proposal and every other branch. After verification, the runtime updates the committed history with the actual verifier features. An approximation can therefore affect the quality of a draft, while the verifier retains control over every emitted token.

\paragraph{Tap selection.} Later verifier layers generally improve correction coverage but leave less time to draft. We select the tap before overlap with verification drops sharply (Appendix~\ref{app:runtime}).

\section{Experiments}\label{sec:experiments}
We evaluate Qwen3-4B, 8B and 14B verifiers \citep{qwen} with DFlash and DSpark at block size 8, and Qwen3-4B with DFlash at block size 16. We use seven benchmarks spanning mathematics, coding and dialogue: GSM8K \citep{gsm}, HumanEval \citep{he}, MATH-500 \citep{math,prm}, AIME25, MBPP \citep{mbpp}, LiveCodeBench \citep{lcb} and MT-Bench \citep{mtbench}. Probes and selectors are trained on Nemotron Math, CodeAlpaca \citep{codealpaca} and Nemotron Chat (Appendix~\ref{app:train}).

\begin{table*}[!t]
\centering
\footnotesize
\setlength{\tabcolsep}{2pt}
\resizebox{\linewidth}{!}{%
\begin{tabular}{@{}lcl rr rr rr rr rr rr rr@{}}\toprule
 & & & \multicolumn{2}{c}{\textbf{GSM8K}} & \multicolumn{2}{c}{\textbf{HumanEval}} & \multicolumn{2}{c}{\textbf{MATH-500}} & \multicolumn{2}{c}{\textbf{AIME25}} & \multicolumn{2}{c}{\textbf{MBPP}} & \multicolumn{2}{c}{\textbf{LCB}} & \multicolumn{2}{c}{\textbf{MT-Bench}}\\
\cmidrule(lr){4-5}\cmidrule(lr){6-7}\cmidrule(lr){8-9}\cmidrule(lr){10-11}\cmidrule(lr){12-13}\cmidrule(lr){14-15}\cmidrule(lr){16-17}
Method & GPUs & Budget & $\times$AR & Gain & $\times$AR & Gain & $\times$AR & Gain & $\times$AR & Gain & $\times$AR & Gain & $\times$AR & Gain & $\times$AR & Gain\\\midrule
Qwen AR (baseline) &  &  & 1.00 & \na & 1.00 & \na & 1.00 & \na & 1.00 & \na & 1.00 & \na & 1.00 & \na & 1.00 & \na\\
\grp{17}{Qwen3-4B $\cdot$ block size 8}
Sequential DFlash & 1 &  & 3.97 & \na & 3.94 & \na & 4.68 & \na & 4.35 & \na & 3.86 & \na & 4.18 & \na & 2.41 & \na\\
\our Ours + DFlash & 1 & 8+4 & \textbf{4.38} & $+41$ & \textbf{4.33} & $+39$ & \textbf{5.19} & $+51$ & \textbf{4.79} & $+44$ & \textbf{4.24} & $+39$ & \textbf{4.55} & $+37$ & \textbf{2.56} & $+14$\\
Sequential DFlash & 2 &  & 4.24 & \na & \rev{4.19} & \na & \rev{4.94} & \na & 4.46 & \na & 4.04 & \na & \rev{4.36} & \na & 2.51 & \na\\
\our Ours + DFlash & 2 & 12+8 & \textbf{4.76} & $+52$ & \rev{\textbf{4.68}} & \rev{$+49$} & \rev{\textbf{5.59}} & \rev{$+66$} & \textbf{5.09} & $+63$ & \textbf{4.54} & $+50$ & \rev{\textbf{4.82}} & $+46$ & \textbf{2.75} & $+24$\\
Sequential DSpark & 1 &  & 4.97 & \na & 4.39 & \na & 5.13 & \na & 4.57 & \na & 4.35 & \na & 4.44 & \na & 3.14 & \na\\
\our Ours + DSpark & 1 & 8+8 & \textbf{5.47} & $+51$ & \textbf{4.82} & $+43$ & \textbf{5.65} & $+51$ & \textbf{4.93} & $+36$ & \textbf{4.79} & $+43$ & \textbf{4.76} & $+32$ & \textbf{3.38} & $+25$\\
Sequential DSpark & 2 &  & 5.23 & \na & \rev{4.61} & \na & \rev{5.34} & \na & 4.65 & \na & 4.46 & \na & 4.55 & \na & 3.23 & \na\\
\our Ours + DSpark & 2 & 12+8 & \textbf{5.92} & $+68$ & \rev{\textbf{5.20}} & \rev{$+60$} & \rev{\textbf{6.09}} & $+75$ & \textbf{5.28} & $+64$ & \textbf{5.01} & $+55$ & \textbf{5.04} & $+49$ & \textbf{3.54} & $+30$\\
\grp{17}{Qwen3-8B $\cdot$ block size 8}
Sequential DFlash & 1 &  & 4.62 & \na & 4.09 & \na & 4.65 & \na & 4.13 & \na & 3.88 & \na & 3.95 & \na & 2.61 & \na\\
\our Ours + DFlash & 1 & 12+4 & \textbf{5.11} & $+49$ & \textbf{4.54} & $+45$ & \textbf{5.16} & $+51$ & \textbf{4.57} & $+45$ & \textbf{4.27} & $+39$ & \textbf{4.32} & $+38$ & \textbf{2.84} & $+23$\\
Sequential DFlash & 2 &  & 4.74 & \na & \rev{4.14} & \na & 4.70 & \na & 4.19 & \na & \rev{3.99} & \na & \rev{3.87} & \na & 2.67 & \na\\
\our Ours + DFlash & 2 & 12+8 & \textbf{5.35} & $+61$ & \rev{\textbf{4.66}} & \rev{$+52$} & \textbf{5.34} & $+65$ & \textbf{4.70} & $+51$ & \rev{\textbf{4.48}} & \rev{$+49$} & \rev{\textbf{4.28}} & \rev{$+41$} & \textbf{2.94} & $+27$\\
Sequential DSpark & 1 &  & 4.91 & \na & 4.41 & \na & 4.96 & \na & 4.41 & \na & 4.23 & \na & 4.19 & \na & 2.89 & \na\\
\our Ours + DSpark & 1 & 12+8 & \textbf{5.37} & $+46$ & \textbf{4.82} & $+41$ & \textbf{5.45} & $+49$ & \textbf{4.86} & $+44$ & \textbf{4.63} & $+40$ & \textbf{4.54} & $+35$ & \textbf{3.10} & $+21$\\
Sequential DSpark & 2 &  & \rev{5.12} & \na & \rev{4.49} & \na & 5.04 & \na & 4.36 & \na & \rev{4.41} & \na & \rev{4.26} & \na & 2.93 & \na\\
\our Ours + DSpark & 2 & 12+8 & \rev{\textbf{5.80}} & \rev{$+68$} & \rev{\textbf{5.04}} & \rev{$+55$} & \textbf{5.75} & $+71$ & \textbf{4.94} & $+58$ & \rev{\textbf{4.93}} & \rev{$+52$} & \rev{\textbf{4.70}} & \rev{$+44$} & \textbf{3.19} & $+26$\\
\grp{17}{Qwen3-14B $\cdot$ block size 8}
Sequential DFlash & 1 &  & 4.82 & \na & 4.16 & \na & 4.67 & \na & 4.16 & \na & 3.91 & \na & 4.03 & \na & 2.73 & \na\\
\our Ours + DFlash & 1 & 8+8 & \textbf{5.19} & $+37$ & \textbf{4.45} & $+28$ & \textbf{5.00} & $+34$ & \textbf{4.38} & $+22$ & \textbf{4.20} & $+29$ & \textbf{4.21} & $+18$ & \textbf{2.85} & $+12$\\
Sequential DFlash & 2 &  & \rev{4.88} & \na & \rev{4.22} & \na & 4.77 & \na & 4.20 & \na & \rev{4.01} & \na & \rev{4.02} & \na & \rev{2.77} & \na\\
\our Ours + DFlash & 2 & \rev{12+8} & \rev{\textbf{5.44}} & $+56$ & \rev{\textbf{4.69}} & \rev{$+47$} & \rev{\textbf{5.33}} & \rev{$+55$} & \rev{\textbf{4.72}} & \rev{$+52$} & \rev{\textbf{4.41}} & $+40$ & \rev{\textbf{4.40}} & \rev{$+38$} & \rev{\textbf{3.01}} & \rev{$+23$}\\
Sequential DSpark & 1 &  & 5.10 & \na & 4.51 & \na & 5.00 & \na & 4.53 & \na & 4.39 & \na & 4.30 & \na & 3.05 & \na\\
\our Ours + DSpark & 1 & 8+8 & \textbf{5.52} & $+41$ & \textbf{4.84} & $+33$ & \textbf{5.38} & $+38$ & \textbf{4.87} & $+34$ & \textbf{4.72} & $+33$ & \textbf{4.53} & $+23$ & \textbf{3.22} & $+17$\\
Sequential DSpark & 2 &  & \rev{5.18} & \na & \rev{4.64} & \na & 5.10 & \na & 4.54 & \na & 4.43 & \na & \rev{4.29} & \na & 3.11 & \na\\
\our Ours + DSpark & 2 & 12+8 & \rev{\textbf{5.79}} & \rev{$+61$} & \rev{\textbf{5.16}} & $+52$ & \textbf{5.73} & $+62$ & \textbf{5.15} & $+61$ & \rev{\textbf{4.94}} & \rev{$+51$} & \rev{\textbf{4.72}} & \rev{$+43$} & \textbf{3.36} & $+25$\\
\grp{17}{Qwen3-4B $\cdot$ block size 16}
Sequential DFlash & 1 &  & 4.76 & \na & 5.05 & \na & 6.04 & \na & 5.59 & \na & 4.64 & \na & 5.11 & \na & 2.64 & \na\\
\our Ours + DFlash & 1 & 12+4 & \textbf{5.23} & $+47$ & \textbf{5.53} & $+48$ & \textbf{6.65} & $+61$ & \textbf{6.18} & $+58$ & \textbf{5.10} & $+46$ & \textbf{5.56} & $+45$ & \textbf{2.85} & $+21$\\
Sequential DFlash & 2 &  & 5.06 & \na & \rev{5.41} & \na & 6.39 & \na & 5.74 & \na & 4.81 & \na & \rev{5.32} & \na & 2.78 & \na\\
\our Ours + DFlash & 2 & 12+4 & \textbf{5.61} & $+54$ & \rev{\textbf{5.99}} & \rev{$+58$} & \textbf{7.13} & $+73$ & \textbf{6.39} & $+65$ & \textbf{5.32} & $+51$ & \rev{\textbf{5.84}} & \rev{$+52$} & \textbf{3.00} & $+22$\\
\bottomrule
\end{tabular}%
}
\caption{\textbf{End-to-end speedup on one and two H200s.} $\times$AR is the speedup over Qwen AR. Gain is the increase over Sequential in percentage points, computed before rounding. LCB denotes LiveCodeBench.}
\label{tab:seven}\label{tab:two}
\end{table*}

Our baselines are autoregressive decoding with the verifier alone (\emph{Qwen AR}) and sequential drafting (\emph{Sequential}). Sequential and \ours{} use the same verifier, drafter and block size. Experiments on one H200 use batch size one, BF16 greedy decoding, CUDA graphs and a 2,048-token total context cap. We report end-to-end speedup over both baselines and acceptance length $\tau$ (tokens per verification cycle). We verify token-for-token agreement with Sequential. Appendices~\ref{app:runtime} and~\ref{app:notes} provide implementation and timing details.

\paragraph{Concurrent runtime.}\label{sec:runtime} On one H200, the verifier and packed drafter use separate streams. A CUDA graph captures the verifier tail, packed drafting, outcome matching and conditional fallback. With two H200s, the second device returns candidate drafts to the first, which verifies tokens and handles misses. End-to-end time includes any wait for these drafts.

\subsection{Comparison with AR and Sequential Drafting}\label{sec:overall}
\ours{} consistently outperforms Sequential across all seven configurations and seven benchmarks on both one and two H200s. For each model, block size and device placement, we select the budget with the highest mean speedup over Sequential on GSM8K and HumanEval and use it unchanged on the other five suites. Table~\ref{tab:seven} shows each method's speedup over Qwen AR and the gain over Sequential. Appendix~\ref{app:budgets} gives the speedup over Sequential for all six budgets.

\begin{table*}[!t]
\centering
\footnotesize
\setlength{\tabcolsep}{4pt}
\resizebox{\linewidth}{!}{%
\begin{tabular}{@{}lcc rrrr rrrr@{}}\toprule
& & & \multicolumn{4}{c}{\textbf{GSM8K}} & \multicolumn{4}{c}{\textbf{HumanEval}}\\
\cmidrule(lr){4-7}\cmidrule(l){8-11}
Method & Block size & H100s & $\times$AR & $\times$JetSpec++ & Reuse (\%) & $\tau$ & $\times$AR & $\times$JetSpec++ & Reuse (\%) & $\tau$\\\midrule
Qwen AR & \na & 1 & 1.00 & 0.35 & \na & 1.000 & 1.00 & 0.40 & \na & 1.000\\
JetSpec++ (cap 4) & 16 & 1 & 2.84 & 1.00 & 87.00 & 7.524 & 2.48 & 1.00 & 82.07 & 6.754\\
\our \ours{} + DFlash & 8 & 1 & 4.56 & 1.60 & 87.04 & 5.898 & 4.03 & 1.63 & 82.91 & 5.226\\
\our {\color{revision}\ours{} + DFlash} & {\color{revision}16} & {\color{revision}1} & {\color{revision}4.47} & {\color{revision}1.57} & {\color{revision}71.71} & {\color{revision}6.189} & {\color{revision}4.55} & {\color{revision}1.83} & {\color{revision}71.19} & {\color{revision}6.373}\\
\our \ours{} + DSpark & 8 & 1 & 4.65 & 1.63 & 81.97 & 6.338 & 4.02 & 1.62 & 78.45 & 5.736\\
\bottomrule
\end{tabular}%
}
\caption{\textbf{Qwen3-8B decode throughput, branch reuse and acceptance length.} Ratios use Qwen AR or four-branch JetSpec++ on one H100 as the baseline. Reuse counts hits per packed launch for \ours{} and per eligible steady-state round for JetSpec++. $\tau$ is the mean number of tokens emitted per round, including the first round.}
\label{tab:jet-h100}
\end{table*}

\begin{figure*}[!t]
\centering
\includegraphics[width=\linewidth]{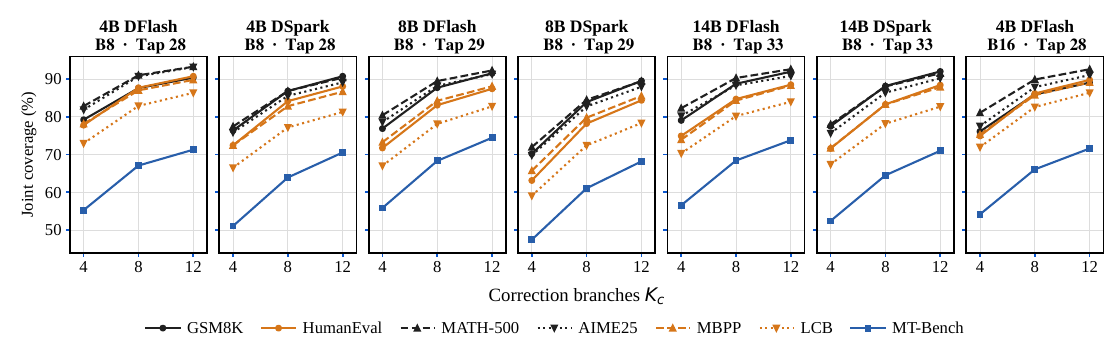}
\caption{\textbf{Correction coverage at the deployed tap.} Each curve gives the percentage of first rejections covered at $K_c=4,8,12$ for one suite. The means across all configurations and suites are 71.3\%, 82.1\% and 86.2\%, respectively.}
\label{fig:deployed}
\end{figure*}

\begin{table*}[!t]
\centering
\footnotesize
\setlength{\tabcolsep}{2.2pt}
\resizebox{\linewidth}{!}{%
\begin{tabular}{@{}lll@{\hspace{6pt}}rrr@{\hspace{6pt}}rrr@{\hspace{6pt}}rrr@{\hspace{6pt}}rrr@{\hspace{6pt}}rrr@{\hspace{6pt}}rrr@{\hspace{6pt}}rrr@{}}\toprule
 & & & \multicolumn{3}{c}{\textbf{GSM8K}} & \multicolumn{3}{c}{\textbf{HumanEval}} & \multicolumn{3}{c}{\textbf{MATH-500}} & \multicolumn{3}{c}{\textbf{AIME25}} & \multicolumn{3}{c}{\textbf{MBPP}} & \multicolumn{3}{c}{\textbf{LCB}} & \multicolumn{3}{c}{\textbf{MT-Bench}}\\
\cmidrule(lr){4-6}\cmidrule(lr){7-9}\cmidrule(lr){10-12}\cmidrule(lr){13-15}\cmidrule(lr){16-18}\cmidrule(lr){19-21}\cmidrule(lr){22-24}
Target & Drafter & $B$ & 4 & 8 & 12 & 4 & 8 & 12 & 4 & 8 & 12 & 4 & 8 & 12 & 4 & 8 & 12 & 4 & 8 & 12 & 4 & 8 & 12\\\midrule
4B & DFlash & 8 & 79.2 & 87.6 & 90.4 & 77.8 & 87.7 & 90.7 & 82.8 & 91.0 & 93.3 & 81.9 & 90.7 & 93.2 & 78.1 & 87.0 & 89.8 & 73.0 & 82.9 & 86.3 & 55.3 & 67.1 & 71.3\\
4B & DSpark & 8 & 76.4 & 86.8 & 90.7 & 72.4 & 84.2 & 88.0 & 77.5 & 86.8 & 90.4 & 75.9 & 85.5 & 89.1 & 72.4 & 82.8 & 86.7 & 66.5 & 77.2 & 81.3 & 51.1 & 63.9 & 70.5\\
8B & DFlash & 8 & 76.9 & 87.7 & 91.5 & 71.7 & 83.1 & 87.4 & 80.4 & 89.5 & 92.3 & 78.6 & 88.2 & 91.3 & 73.3 & 84.2 & 88.1 & 67.0 & 78.1 & 82.8 & 55.9 & 68.3 & 74.5\\
8B & DSpark & 8 & 70.2 & 83.9 & 89.5 & 63.1 & 78.2 & 84.4 & 72.0 & 84.5 & 89.4 & 69.8 & 82.8 & 88.0 & 65.7 & 79.8 & 85.5 & 59.1 & 72.4 & 78.3 & 47.5 & 61.1 & 68.2\\
14B & DFlash & 8 & 79.0 & 88.8 & 92.0 & 74.9 & 84.7 & 88.5 & 82.3 & 90.3 & 92.6 & 80.2 & 88.3 & 90.8 & 73.9 & 84.3 & 88.3 & 70.3 & 80.2 & 84.0 & 56.6 & 68.4 & 73.8\\
14B & DSpark & 8 & 77.5 & 88.2 & 92.0 & 71.6 & 83.3 & 88.4 & 78.0 & 88.0 & 91.5 & 75.7 & 86.4 & 90.2 & 71.7 & 83.3 & 87.8 & 67.4 & 78.2 & 82.7 & 52.4 & 64.5 & 71.0\\
\midrule
4B & DFlash & 16 & 76.1 & 86.0 & 89.0 & 74.9 & 86.2 & 89.8 & 81.1 & 89.9 & 92.6 & 77.5 & 87.9 & 91.1 & 75.3 & 85.8 & 89.1 & 72.0 & 82.6 & 86.4 & 54.2 & 66.1 & 71.6\\
\bottomrule\end{tabular}%
}
\caption{\textbf{Joint correction coverage at the deployed tap} (\%). Columns within each suite give $K_c=4,8,12$. A hit requires the correct position and token. LCB denotes LiveCodeBench.}
\label{tab:five}
\end{table*}

\paragraph{One H200.} Across the 49 configuration--suite combinations, \ours{} achieves a 1.04--1.11\x{} speedup over Sequential (1.09\x{} on average), gaining 12--61\pp{} in AR-normalized speedup. At the selected budgets, 83\% of cycles reuse a prepared draft on average. At a common $8+4$ budget, acceptance length falls relative to Sequential by 0.7\% on average and at most 1.5\% (Appendix~\ref{app:delta-tau}).

\paragraph{Two H200s.}\label{sec:twogpu} Running the packed drafter on a second GPU yields a 1.08--1.14\x{} speedup over the paired Sequential baseline (\rev{1.12}\x{} on average), gaining 22--75\pp{} in AR-normalized speedup. At the selected budgets, the runtime reuses a prepared draft in \rev{85.7\%} of cycles on average.

\subsection{Decode Throughput on the JetSpec++ Engine}\label{sec:jetspec}
Table~\ref{tab:jet-h100} compares decode throughput on one H100 using Qwen3-8B. \ours{} prepares eight correction branches and four bonus branches. The baseline is JetSpec++ Fast J1-R1 with block size 16 and a four-branch cap. With DFlash at block size 8, \ours{} achieves 1.60\x{} the baseline throughput on GSM8K and 1.63\x{} on HumanEval. With DSpark, the ratios are 1.63\x{} and 1.62\x{}, respectively. When both methods use block size 16, \ours{} with DFlash achieves 1.57\x{} and 1.83\x{} the throughput of JetSpec++ on GSM8K and HumanEval, respectively. Table~\ref{tab:jet-caps} compares JetSpec++ with branch caps of 4 and 12 on one and two H100s.

\begin{figure*}[!t]
\centering
\includegraphics[width=\linewidth]{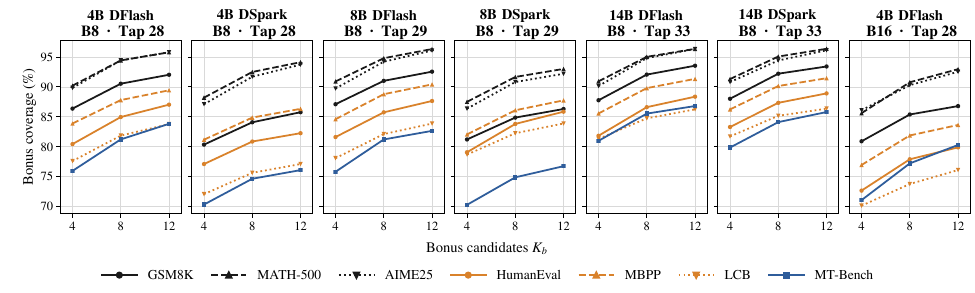}
\caption{\textbf{Bonus coverage by budget.} The vertical axis gives the percentage of eligible full accepts whose next token appears among the $K_b$ selected anchors. Mean coverage is 82.4\%, 86.6\% and 88.3\% for $K_b=4,8,12$, respectively.}
\label{fig:bonussweep}
\end{figure*}

\begin{table*}[!t]
\centering
\footnotesize
\setlength{\tabcolsep}{2.2pt}
\resizebox{\linewidth}{!}{%
\begin{tabular}{@{}lll@{\hspace{6pt}}rrr@{\hspace{6pt}}rrr@{\hspace{6pt}}rrr@{\hspace{6pt}}rrr@{\hspace{6pt}}rrr@{\hspace{6pt}}rrr@{\hspace{6pt}}rrr@{}}\toprule
 & & & \multicolumn{3}{c}{\textbf{GSM8K}} & \multicolumn{3}{c}{\textbf{HumanEval}} & \multicolumn{3}{c}{\textbf{MATH-500}} & \multicolumn{3}{c}{\textbf{AIME25}} & \multicolumn{3}{c}{\textbf{MBPP}} & \multicolumn{3}{c}{\textbf{LCB}} & \multicolumn{3}{c}{\textbf{MT-Bench}}\\
\cmidrule(lr){4-6}\cmidrule(lr){7-9}\cmidrule(lr){10-12}\cmidrule(lr){13-15}\cmidrule(lr){16-18}\cmidrule(lr){19-21}\cmidrule(lr){22-24}
Target & Drafter & $B$ & 4 & 8 & 12 & 4 & 8 & 12 & 4 & 8 & 12 & 4 & 8 & 12 & 4 & 8 & 12 & 4 & 8 & 12 & 4 & 8 & 12\\\midrule
4B & DFlash & 8 & 86.4 & 90.5 & 92.0 & 80.4 & 84.9 & 87.0 & 90.2 & 94.5 & 95.8 & 89.8 & 94.5 & 95.8 & 83.9 & 87.8 & 89.4 & 77.5 & 81.8 & 83.8 & 75.9 & 81.2 & 83.8\\
4B & DSpark & 8 & 80.3 & 84.1 & 85.8 & 77.0 & 80.8 & 82.2 & 88.2 & 92.5 & 94.2 & 87.1 & 91.7 & 93.7 & 81.1 & 84.8 & 86.3 & 72.0 & 75.6 & 77.0 & 70.2 & 74.6 & 76.0\\
8B & DFlash & 8 & 87.1 & 91.0 & 92.6 & 81.6 & 85.7 & 87.6 & 90.9 & 94.8 & 96.4 & 89.7 & 94.2 & 96.1 & 84.6 & 88.8 & 90.4 & 78.0 & 82.1 & 83.8 & 75.8 & 81.2 & 82.6\\
8B & DSpark & 8 & 81.2 & 84.8 & 86.3 & 79.0 & 83.8 & 85.8 & 87.5 & 91.7 & 93.0 & 86.3 & 90.8 & 92.2 & 82.0 & 86.1 & 87.7 & 78.6 & 82.2 & 83.9 & 70.2 & 74.8 & 76.7\\
14B & DFlash & 8 & 87.8 & 92.1 & 93.6 & 81.8 & 86.6 & 88.4 & 90.9 & 95.0 & 96.4 & 90.1 & 94.8 & 96.4 & 85.5 & 89.8 & 91.3 & 81.3 & 84.7 & 86.2 & 81.0 & 85.5 & 86.8\\
14B & DSpark & 8 & 88.0 & 92.2 & 93.4 & 83.3 & 87.3 & 88.9 & 91.3 & 95.1 & 96.4 & 90.8 & 94.4 & 96.2 & 86.2 & 90.2 & 91.5 & 81.7 & 85.2 & 86.3 & 79.8 & 84.1 & 85.8\\
\midrule
4B & DFlash & 16 & 80.9 & 85.4 & 86.8 & 72.6 & 77.8 & 79.8 & 85.6 & 90.8 & 93.0 & 86.1 & 90.3 & 92.5 & 76.9 & 81.8 & 83.6 & 70.1 & 73.7 & 76.0 & 71.0 & 77.2 & 80.2\\
\bottomrule\end{tabular}%
}
\caption{\textbf{Bonus coverage} (\%). Columns within each suite give $K_b=4,8,12$ on the same eligible full accepts using the one-H200 shortlist. LCB denotes LiveCodeBench.}
\label{tab:fivebonus}
\end{table*}

\subsection{Probe Results}\label{sec:proberesults}
We measure joint correction coverage, the fraction of first rejections for which a selected branch matches both the rejection position and the correction token. Across the 49 configuration--suite combinations, the equally weighted mean coverage is 71.3\%, 82.1\%, and 86.2\% at $K_c=4$, 8, and 12, respectively (Table~\ref{tab:five}, Figure~\ref{fig:deployed}). At $K_c=8$, coverage ranges from 72\% to 91\% for math and code, and from 61\% to 69\% for MT-Bench. In Table~\ref{tab:five}, six configurations use a fitted candidate selector after the probe, while Qwen3-8B with DSpark uses the probe alone.

In a separate comparison on GSM8K and HumanEval, we apply the probe and selector to all seven configurations using the same candidate pools as the drafter-only baseline (Table~\ref{tab:conf}). At $K_c=8$, mean coverage rises from 75.7\% to 85.9\%, a gain of 10.2 percentage points overall (13.8 for DFlash and 5.3 for DSpark). On two H200s with Qwen3-4B, DFlash ($B=16$) and a fixed $4+4$ budget, verifier guidance raises the end-to-end speedup over Sequential from 1.063\x{} on GSM8K and 1.064\x{} on HumanEval to 1.093\x{} on both benchmarks (Table~\ref{tab:paired}). Appendix~\ref{app:probe} reports coverage across verifier layers (Figure~\ref{fig:probe}).

\subsection{Bonus Selector Results}\label{sec:bonusresults}
When the verifier accepts the full block and decoding continues, its next token appears among the selector's top four candidates in 82.4\% of cases on average. Increasing the budget to eight raises coverage by 4.2 percentage points. Four more candidates add a further 1.7 points (Table~\ref{tab:fivebonus} and Figure~\ref{fig:bonussweep}).

\section{Conclusion}\label{sec:conclusion}
\ours{} uses the verifier's intermediate states to decide which continuations to draft before verification ends. On GSM8K and HumanEval, the probe and selector cover 85.9\% of first rejections with eight candidates, compared with 75.7\% for drafter confidence alone. By predicting both where the accepted prefix ends and which token follows it, the method lets a frozen drafter prepare the next block without changing how the verifier selects tokens.

A correct prediction saves time when the drafter prepares the matching block during verification. On a shared GPU, preparing more candidates can also slow the verifier. On one H200, \ours{} reuses a prepared block in 83\% of cycles on average and achieves a mean end-to-end speedup of 1.09\x{} over sequential drafting across seven suites. With a second H200 for drafting, the mean speedup over the paired sequential baseline is \rev{1.12}\x{}. Both placements preserve the sequential outputs under greedy decoding.

\section*{Limitations}\label{sec:limitations}
We evaluate greedy decoding one request at a time. With sampling, the verifier can select a different correction or bonus token, so branch reuse may change. Under iteration-level scheduling \citep{orca}, other requests can occupy the GPU while verification runs, leaving less capacity for concurrent drafting. We also fix the tap layer and branch budget for each configuration. An uncertain prediction receives the same number of branches as a confident one, even when the extra drafting work yields no reusable block.

\clearpage
\appendix

\section{Training Details}\label{app:train}
We freeze both the verifier and the drafter when fitting \ours{}. The outcome probe, candidate selector and bonus selector are specific to each model pair, block size and layer configuration. We use Nemotron Math, Nemotron Chat and CodeAlpaca for training and exclude all evaluation prompts.

\paragraph{DFlash fine-tuning for Qwen3-4B.}
We first adapt \texttt{z-lab/Qwen3-4B-DFlash-b16} to block size 8 (one anchor and seven masks) while keeping Qwen3-4B frozen. The training split contains 256 prompts from each source above. We weight earlier positions more heavily in both cross-entropy and KL distillation. The KL term treats the verifier's top 64 tokens individually and pools the remaining probability mass. We run 100 AdamW updates on one GPU with 512 blocks per update, microbatches of eight, weight decay 0.01 and seed 45. We use a base learning rate of $2\times10^{-5}$, five warmup steps and cosine decay. Forward and backward passes use BF16, while master weights and optimizer moments use FP32. We compare the initial and fine-tuned drafters on GSM8K at block size 8 using $\tau$ and exact sequence agreement.

\paragraph{Correction probe.} We allocate 1,000 optimizer updates to each routing probe. We first fit the rank-256 base scorer using the native drafter's proposed token and eight alternatives at each position, with frozen token embeddings. The fitted scorer and its acceptance calibration are then frozen while the probability-aware head is refined. Appendix~\ref{app:probe} specifies the training data, refinement objective and checkpoint selection.

\paragraph{Bonus selector.} Training examples are fully accepted blocks for which decoding continues. The input is the intermediate verifier state at the last row of the block; the label is the next token selected by the completed verifier. For each target--drafter pair, we train only the two rank-64 residual matrices (0.33M, 0.52M and 0.66M parameters for Qwen3-4B, 8B and 14B, respectively). We use 400 AdamW updates with vocabulary cross-entropy and a ranking loss that encourages the correct token to score above the fourth-highest competing token. The checkpoint with the most top-four hits on the development set is selected from evaluations every 50 updates, including step zero.

\paragraph{Bonus vocabulary projection.}\label{app:shortlist}
We count bonus tokens on fully accepted training blocks, normalize counts within each training domain and average the three frequency distributions with equal weights. We test shortlist widths of 4,096, 8,192 and 16,384 in order, keeping the first that matches or exceeds the prior list's development inclusion count in every domain. If none qualifies, we retain the prior. For ordered token IDs $S$ and output matrix $W$, we compute $W[S,:]\operatorname{RMSNorm}(\tilde h)$ and map the top $K_b$ row indices back through $S$. Ranking requires no softmax.

The default shortlist contains 16,384 of 151,936 output rows. Qwen3-4B DFlash at block size 16 uses 4,096 rows on both placements. Qwen3-4B DSpark uses 4,096 on one H200 and 16,384 on two. Table~\ref{tab:fivebonus} evaluates the one-H200 lists. On one GPU, we fold the residual and normalization weights into the selected rows before graph capture. The common positive RMS denominator does not affect ranking in exact arithmetic. On two GPUs, the second GPU applies the adapter and normalization explicitly using its local copy of the selected rows.

\paragraph{Early-context adapter.} During sequential decoding, we record each token's hidden state at both the draft start layer and the late context layer. Using the notation of Eq.~\ref{eq:early}, the full and uncorrected early contexts before normalization are
\begin{align}
 z_{\mathrm{full}}&=\sum_k W_kh^{(\ell_k)}+W_{\mathrm{late}}h^{(\ell_{\mathrm{late}})},\\
 z_{\mathrm{early}}&=\sum_k W_kh^{(\ell_k)}+W_{\mathrm{late}}h^{(s)}.
\end{align}
We fit the residual $U_aV_a h^{(s)}$ to approximate the missing projected contribution
$z_{\mathrm{full}}-z_{\mathrm{early}}=W_{\mathrm{late}}(h^{(\ell_{\mathrm{late}})}-h^{(s)})$, rather than reconstructing the verifier's entire late hidden state. The residual rank is 128 for Qwen3-4B and 256 for Qwen3-8B and 14B. For 8B and 14B, supervision uses committed token rows from native trajectories, disjoint training and validation prompts, and a 128-token rollout cap. We fit the context calibration weights by closed-form ridge regression, choosing the regularization strength that minimizes relative mean squared error on the validation set. This fit requires no gradient updates. Benchmark prompts are excluded from adapter fitting.

\section{Probe Fitting Details}\label{app:probe}
\paragraph{Training data and supervision.} For each native sequential cycle, we record the state $h_i$ preceding each draft token $d_i$, its eight alternatives $C_i$, and the drafter distribution $q_i$. The completed verifier supplies binary agreement labels up to and including the first rejection, together with the correction token at that position. Positions after the first rejection are excluded from supervision because their prefixes are no longer valid. Fully accepted blocks contribute agreement labels at every draft position. The verifier correction is never inserted into the candidate pool.

\begin{figure}[!t]
\centering
\includegraphics[width=\linewidth]{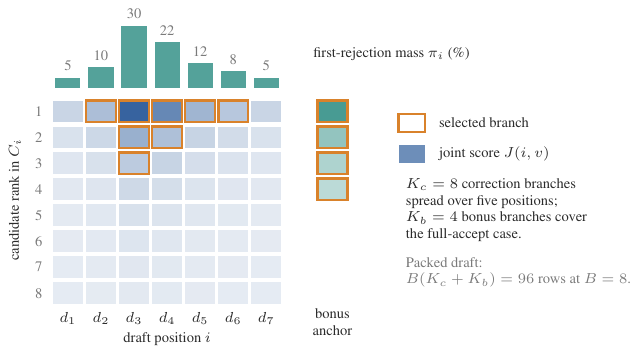}
\caption{\textbf{Allocating correction branches at block size 8.} Each cell represents a rejection position and a replacement token. We rank the cells by $J(i,v)$ (Eq.~\ref{eq:joint}) and select the top $K_c$ across the block. Values are illustrative.}
\label{fig:alloc}
\end{figure}

\paragraph{Frozen base and combined head.} After training the base scorer in Eq.~\ref{eq:tokenscore}, we freeze its weights and the coefficients of its acceptance calibration. The calibration uses the confidence vector $c_i$ defined in Section~\ref{sec:probe} and the margin $m_i=s_i(d_i)-\max_{v\in C_i^{(m)}}s_i(v)$, where $C_i^{(m)}$ contains the first $m$ alternatives in drafter order. The combined head learns only the hidden-state coefficient $w_h$ in Eq.~\ref{eq:head} and a shared correction-logit scale $\alpha$ in Eq.~\ref{eq:correction}. It therefore adds $d+1$ trainable scalars to the frozen base.

\paragraph{Confidence and position extensions.} We optionally refine the combined head by replacing its shared correction scale $\alpha$ with a position-dependent scale:
\begin{align}
 \alpha_i^{\mathrm{conf}}&=\alpha+g\tanh(\ell_{i1}-\ell_{i2}),\\
 \alpha_i^{\mathrm{pos}}&=\alpha+v_i.
\end{align}

\begin{table*}[!t]
\centering
\normalsize
\setlength{\tabcolsep}{6pt}
\begin{tabular*}{\linewidth}{@{\extracolsep{\fill}}lll c c l r@{}}\toprule
Block & Target & Drafter & Tap & $m$ & Selected head & Parameters\\\midrule
8 & 4B & DFlash & H28 & 4 & confidence & 2,562\\
8 & 4B & DSpark & H28 & 8 & combined & 2,561\\
8 & 8B & DFlash & H29 & 8 & position & 4,104\\
8 & 8B & DSpark & H29 & 8 & position & 4,104\\
8 & 14B & DFlash & H33 & 8 & position & 5,128\\
8 & 14B & DSpark & H33 & 8 & position & 5,128\\
16 & 4B & DFlash & H28 & 8 & confidence & 2,562\\\bottomrule
\end{tabular*}
\caption{Per-pair settings of the probability-aware head. $m$ is the number of alternatives in the margin. Parameters exclude the frozen rank-256 scorer and the early-context adapter.}
\label{tab:probefit}
\end{table*}

Here $\ell_{i1}$ and $\ell_{i2}$ are the full-vocabulary drafter log-probabilities of the first two alternatives in drafter order. The confidence variant learns a single coefficient $g$ that modulates the scale according to their log-probability gap; the position variant learns one offset $v_i$ per draft position. Each variant is fitted separately with the combined-head parameters frozen. Table~\ref{tab:probefit} gives the deployed head settings.

\paragraph{Training objective.} The probability-aware refinement optimizes the acceptance estimates, conditional correction probabilities and block-level outcome ranking jointly:
\begin{equation}
\begin{aligned}
 \mathcal L ={}& \mathcal L_{\mathrm{BCE}}^{\text{agreement}}
              +\eta\,\mathcal L_{\mathrm{CE}}^{\text{correction}}\\
 &+\zeta\,\mathbb E\operatorname{softplus}\!\bigl(
 0.3+\log J^{-}_{(8)}-\log J_{\mathrm{true}}\bigr).
\end{aligned}
\end{equation}
The binary cross-entropy (BCE) term uses the observed agreement labels. The correction cross-entropy (CE) and ranking terms are evaluated only at first rejections whose true correction is in $C_i$. In the ranking loss, $J_{\mathrm{true}}$ is the joint score (Eq.~\ref{eq:joint}) of the true outcome and $J^{-}_{(8)}$ is the eighth-highest score among all competing outcomes in the block. The loss encourages the correct outcome to enter the top eight with a log-score margin of 0.3. Corrections outside the pool contribute only to the agreement loss. The position variant additionally penalizes the mean squared offsets with weight 0.01.

\begin{table*}[!t]
\centering
\footnotesize
\setlength{\tabcolsep}{4pt}
\resizebox{\linewidth}{!}{%
\begin{tabular}{@{}lll rr rr rr@{\hspace{10pt}}rr rr rr@{}}\toprule
 & & & \multicolumn{6}{c}{\textbf{GSM8K}} & \multicolumn{6}{c}{\textbf{HumanEval}}\\
\cmidrule(lr){4-9}\cmidrule(l){10-15}
 & & & \multicolumn{2}{c}{$K{=}4$} & \multicolumn{2}{c}{$K{=}8$} & \multicolumn{2}{c}{$K{=}12$} & \multicolumn{2}{c}{$K{=}4$} & \multicolumn{2}{c}{$K{=}8$} & \multicolumn{2}{c}{$K{=}12$}\\
Target & Drafter & $B$ & D & V & D & V & D & V & D & V & D & V & D & V\\\midrule
4B & DFlash & 8 & 60.4 & \textbf{79.2} & 74.6 & \textbf{87.6} & 81.1 & \textbf{90.4} & 60.3 & \textbf{77.8} & 74.8 & \textbf{87.7} & 81.5 & \textbf{90.7}\\
4B & DSpark & 8 & 70.0 & \textbf{76.4} & 82.0 & \textbf{86.8} & 87.0 & \textbf{90.7} & 62.3 & \textbf{72.4} & 75.2 & \textbf{84.2} & 81.3 & \textbf{88.0}\\
8B & DFlash & 8 & 63.0 & \textbf{76.9} & 77.4 & \textbf{87.7} & 83.3 & \textbf{91.5} & 56.7 & \textbf{71.7} & 70.5 & \textbf{83.1} & 78.2 & \textbf{87.4}\\
8B & DSpark & 8 & 72.4 & \textbf{75.7} & 84.1 & \textbf{87.1} & 88.8 & \textbf{91.4} & 64.1 & \textbf{68.8} & 77.0 & \textbf{81.0} & 82.8 & \textbf{86.3}\\
14B & DFlash & 8 & 62.7 & \textbf{79.0} & 76.8 & \textbf{88.8} & 83.0 & \textbf{92.0} & 55.5 & \textbf{74.9} & 69.1 & \textbf{84.7} & 76.4 & \textbf{88.5}\\
14B & DSpark & 8 & 72.4 & \textbf{77.5} & 83.8 & \textbf{88.2} & 88.6 & \textbf{92.0} & 62.9 & \textbf{71.6} & 76.8 & \textbf{83.3} & 83.4 & \textbf{88.4}\\
4B & DFlash & 16 & 53.7 & \textbf{76.1} & 68.5 & \textbf{86.0} & 75.8 & \textbf{89.0} & 54.6 & \textbf{74.9} & 69.3 & \textbf{86.2} & 76.6 & \textbf{89.8}\\
\midrule
\multicolumn{3}{@{}l}{Mean} & 65.0 & \textbf{77.3} & 78.2 & \textbf{87.4} & 83.9 & \textbf{91.0} & 59.5 & \textbf{73.2} & 73.2 & \textbf{84.3} & 80.0 & \textbf{88.5}\\\bottomrule
\end{tabular}%
}
\caption{\textbf{Drafter confidence alone versus verifier guidance} (joint outcome coverage, \%, on identical native trajectories). \emph{D}: ranking from the drafter's token probabilities only. \emph{V}: probe on intermediate verifier states with the candidate selector. Both rankings use the same eight drafter alternatives per position. This comparison uses the selector for all seven configurations}
\label{tab:conf}
\end{table*}

\paragraph{Optimization and selection.} Each refinement stage uses up to 500 AdamW updates with minibatches of 64 cycles and weight decay 0.01. Learning rates decay exponentially from $10^{-4}$ for $w_h$, 0.025 for $\alpha$ and 0.015 for an extension coefficient. Residual parameters are initialized to zero; the two 8B configurations reuse their previously fitted combined-head weights. Checkpoints are evaluated every 50 updates, including step zero, and selected by development joint hit count at $K_c=8$, with the sum of hit counts at $K_c=4$ and $K_c=12$ breaking ties. Held-out trajectories are used only for evaluation.

\paragraph{Candidate selector.} The optional linear selector rescores the same pairs. It assigns separate weights to the three terms of $\log J(i,v)$, namely $\sum_{j<i}\log a_j$, $\log(1-a_i)$ and $\log p_i(v)$. It also uses the three entries of $c_i$ and the relative log-probability $\log q_i(v)-\max_{v'\in C_i}\log q_i(v')$. Table~\ref{tab:params} excludes the selector's seven weights, $B-1$ position biases and eight biases for rank in drafter order (22 scalars at $B=8$).

We initialize the first three weights to one and all other selector parameters to zero, recovering the probe ranking. We freeze the probe and fit the selector on first rejections whose correction lies in $C_i$. We use L-BFGS to minimize domain-balanced cross-entropy over all candidate pairs in each block, penalizing squared deviations from initialization. We try penalty weights of 0.001, 0.01 and 0.1 and keep the initialization unless a fit improves the sum of top-four and top-eight hit rates averaged across development domains.

\paragraph{Probe evaluation.} We replay native sequential trajectories with the deployed ranking for each configuration (Table~\ref{tab:five}). Corrections outside the candidate pool count as misses.

\paragraph{Verifier guidance versus drafter confidence.}\label{sec:conf}
We compare the probe and candidate selector together with a drafter-only baseline on identical native trajectories and with the same candidate pools. The baseline substitutes $a_i=q_i(d_i)$ in Eq.~\ref{eq:joint} and normalizes the drafter probabilities over $C_i$ to obtain $p_i(v)$. Both rankings allocate the same number of branches globally across the block. Table~\ref{tab:conf} shows that verifier guidance improves coverage without expanding the candidate pool, with larger gains for DFlash than for the confidence-aware DSpark drafter.

\begin{figure*}[!t]
\centering
\includegraphics[width=\linewidth]{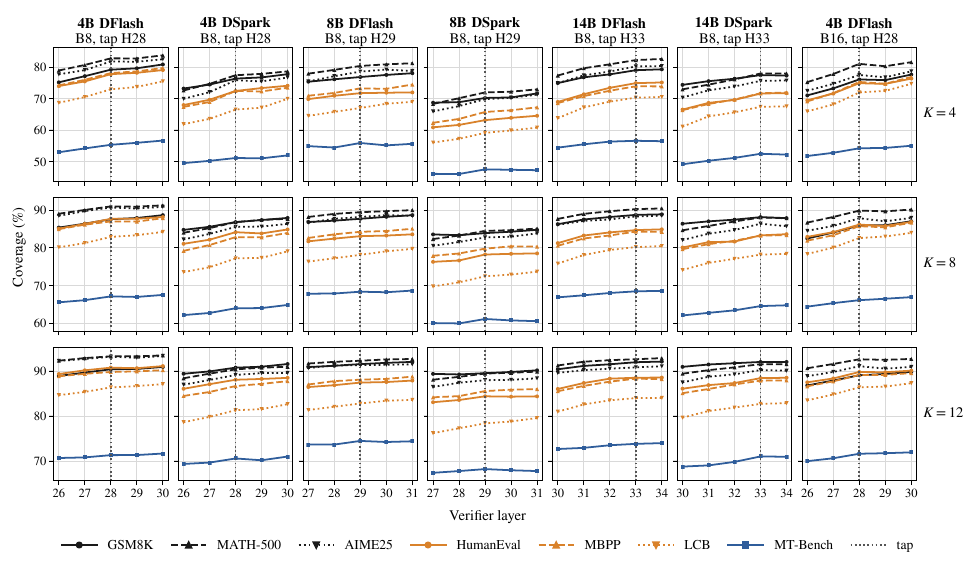}
\caption{\textbf{Correction coverage by verifier layer.} Rows show $K_c=4,8,12$. Black, orange and blue denote math, code and MT-Bench, respectively. Dotted lines mark the selected taps.}
\label{fig:probe}
\end{figure*}

\begin{table}[!t]
\centering
\footnotesize
\setlength{\tabcolsep}{2pt}
\begin{tabular*}{\linewidth}{@{\extracolsep{\fill}}lcc@{}}\toprule
& \multicolumn{2}{c}{Speedup over Sequential}\\
\cmidrule(l){2-3}
Benchmark & Drafter confidence & Verifier probe\\\midrule
GSM8K & 1.063\x{} & 1.093\x{}\\
HumanEval & 1.064\x{} & 1.093\x{}\\\bottomrule
\end{tabular*}
\caption{\rev{\textbf{End-to-end speedup for Qwen3-4B with DFlash ($B=16$) on two H200s.} Both rankings use four correction and four bonus branches.}}
\label{tab:paired}
\end{table}

\rev{Both runs use the same architecture, frozen drafter, and budget of four correction and four bonus branches. Only the ranking used to select candidates for reuse changes: one run uses drafter confidence and the other uses the verifier-guided probe. (Table~\ref{tab:paired}).}

\paragraph{Layer sweep.} For each neighboring layer, we initialize the probe and head from the deployed tap, train for 1,000 updates and select a checkpoint on mixed-domain development data. We keep the ranking procedure fixed and use the original weights at the deployed tap (Figure~\ref{fig:probe}).

\section{Runtime Details}\label{app:runtime}
\paragraph{CUDA-graph execution.} Before the verifier reaches the tap layer, the draft stream prepares candidate IDs, confidence features and embeddings from the current proposal. Verifier-dependent scoring uses the observed or predicted tap state. A whole-cycle CUDA graph captures the verifier tail, packed drafting, on-device outcome matching and the device-conditional fallback. Fixed branch capacities $K_c,K_b$ and static buffers allow graph replay even as candidate outcomes change between cycles. The paired Sequential and Ours H200 runs use the same graph mode.

\begin{figure*}[!t]
\centering
\includegraphics[width=.86\linewidth]{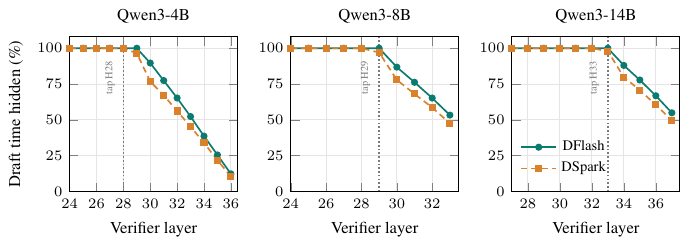}
\caption{\textbf{Drafting overlap by launch layer.} Each point shows the minimum fraction of drafting time that overlaps verification (one H200, block size 8, $4+4$ branches). Dotted lines mark the selected taps.}
\label{fig:layers}
\end{figure*}

\paragraph{Choosing the tap layer.}\label{sec:layers}
We compare correction coverage across layers (Figure~\ref{fig:probe}) with the drafting time hidden by verification (Figure~\ref{fig:layers}). To isolate overlap from ranking time, we launch the drafter at successive verifier layers with four correction and four bonus branches already prepared. We select layers 28, 29 and 33 for Qwen3-4B, 8B and 14B, respectively.

\begin{table*}[!t]
\centering
\normalsize
\setlength{\tabcolsep}{7pt}
\begin{tabular*}{\linewidth}{@{\extracolsep{\fill}}lll cccc@{}}\toprule
Target & Drafter & $B$ & Prepare ($p$) & Rank ($e$) & Start ($s$) & Update ($u$)\\\midrule
4B & DFlash & 8 & H27 & H28 & H30 & H34\\
4B & DSpark & 8 & H27 & H28 & H30 & H34\\
8B & DFlash & 8 & H28 & H29 & H31 & H34\\
8B & DSpark & 8 & H28 & H29 & H29 & --\\
14B & DFlash & 8 & H32 & H33 & H33 & H38\\
14B & DSpark & 8 & H32 & H33 & H33 & H38\\
\midrule
4B & DFlash & 16 & H27 & H28 & H32 & --\\\bottomrule
\end{tabular*}
\caption{\textbf{Layer schedule of each pair} (one H200). H$n$ is the state after $n$ verifier layers. \emph{Prepare}: the candidate pool is built. \emph{Rank}: the probe and the bonus selector choose the outcomes. \emph{Start}: the packed draft starts with early context. \emph{Update}: the last two drafter layers read the observed late state; --: early context is kept through all drafter layers.}
\label{tab:schedule}
\end{table*}

\paragraph{Device placement and contention.} On one H200, the verifier and packed drafter use separate CUDA streams. A CUDA green context assigns 64 SMs to the drafter. The verifier can use the entire GPU. The packed drafter uses optimized kernels to reduce contention during verification. The verifier, sequential drafter and fallback drafter use stock kernels with PyTorch SDPA. On two H200s, the packed drafter runs on the second GPU, the verifier, sequential and fallback drafter, all use stock kernels with PyTorch SDPA. The two GPUs communicate over NVLink within the same node.

\paragraph{Draft completion.} For DSpark, the packed backbone runs during verification. The runtime combines the drafter and verifier vocabulary projections, then runs the Markov readout only for the branch the verifier selects. On two H200s, the second device computes candidate drafts and returns them to the first. A miss triggers a fresh draft on the verifier's device. Tables~\ref{tab:schedule} and~\ref{tab:schedule2} give the layer schedules.

\begin{table*}[!t]
\centering
\footnotesize
\setlength{\tabcolsep}{3pt}
\begin{tabular*}{\linewidth}{@{\extracolsep{\fill}}lll>{\raggedright\arraybackslash}p{.46\linewidth} ccc@{}}\toprule
Target & Drafter & $B$ & Suites & Rank & Start ($s$) & Update ($u$)\\\midrule
4B & DFlash & 8 & GSM8K, MT-Bench, HumanEval, MBPP, LiveCodeBench & H28 & H30 & H33\\
4B & DFlash & 8 & MATH-500, AIME25 & H28 & H29 & H33\\
4B & DSpark & 8 & all seven suites & H27 & H28 & H32\\
8B & DFlash & 8 & all seven suites & H29 & H30 & H33\\
8B & DSpark & 8 & all seven suites & H28 & H29 & H32\\
14B & DFlash & 8 & GSM8K, MT-Bench, MATH-500, AIME25 & H33 & H33 & H37\\
14B & DFlash & 8 & HumanEval, MBPP, LiveCodeBench & H33 & H34 & H37\\
14B & DSpark & 8 & GSM8K, MT-Bench & H32 & H33 & H36\\
14B & DSpark & 8 & HumanEval, MBPP, LiveCodeBench, MATH-500, AIME25 & H32 & H32 & H36\\
\midrule
4B & DFlash & 16 & GSM8K, MT-Bench, MATH-500, AIME25 & H28 & H28 & H33\\
4B & DFlash & 16 & HumanEval, MBPP, LiveCodeBench & H28 & H29--H30 & H33\\\bottomrule
\end{tabular*}
\caption{\textbf{Layer schedule in the two-GPU configuration.} \emph{Rank}, \emph{Start} and \emph{Update} as in Table~\ref{tab:schedule}. The DSpark pairs rank one layer before the tap and forecast the tap state.}
\label{tab:schedule2}
\end{table*}

\begin{table*}[!t]
\centering
\footnotesize
\setlength{\tabcolsep}{4pt}
\resizebox{\linewidth}{!}{%
\begin{tabular}{@{}clrrrrrr@{}}\toprule
\multicolumn{2}{c}{Block size 16} & \multicolumn{2}{c}{Branch reuse (\%)} & \multicolumn{2}{c}{Acceptance length ($\tau$)} & \multicolumn{2}{c}{Speedup over Qwen AR}\\
\cmidrule(lr){3-4}\cmidrule(lr){5-6}\cmidrule(lr){7-8}
H100s & Suite & 4 branches & 12 branches & 4 branches & 12 branches & 4 branches & 12 branches\\\midrule
1 & GSM8K     & 87.00 & 87.33 & 7.524 & 7.521 & $2.84\times$ & $2.39\times$\\
1 & HumanEval & 82.07 & 82.81 & 6.754 & 6.758 & $2.48\times$ & $2.10\times$\\\addlinespace[2pt]
2 & GSM8K     & 86.99 & 87.33 & 7.524 & 7.521 & $5.25\times$ & $3.91\times$\\
2 & HumanEval & 82.07 & 82.81 & 6.754 & 6.758 & $4.64\times$ & $3.43\times$\\\bottomrule
\end{tabular}%
}
\caption{\textbf{Effect of raising the JetSpec++ branch cap from 4 to 12 at fixed block size $B=16$.} Decode speedup is the JetSpec++ decode token rate divided by the Qwen3-8B AR rate on one H100 for the same suite. Qwen AR is $1.00\times$. Acceptance length ($\tau$) is the mean number of tokens emitted per round, including the first round.}
\label{tab:jet-caps}
\end{table*}

\section{Overhead of JetSpec++ Foresight}\label{app:overhead}
JetSpec++ supplements its five-layer drafter with a 12-layer foresight adapter and an outcome decoder that reuses two target layers, the final normalization and the output head \citep{jetspec}. For Qwen3-8B, the reported adapter and trained drafter contain 2.32B and 1.05B trainable parameters, respectively; the outcome decoder uses frozen target weights. A foresight call runs the adapter and decoder once. For a cached draft with $J$ refreshes, the architecture runs $J+1$ drafter passes and up to $J$ additional foresight calls.

In the served Qwen3-8B configuration ($J=1$, one refresh), the initial prediction and refresh require two foresight calls, alongside two drafter passes: $2\times14+2\times5=38$ transformer-layer passes, compared with 36 layers in one verifier pass. Adapter and drafter layers contain approximately 0.19B and 0.21B parameters per layer, respectively, versus roughly 0.2B per verifier layer. On a per-row basis, the added speculative depth is thus comparable to the verifier depth. This count is an architectural estimate, not a measure of FLOPs or latency: it does not account for the number of processed rows or the cost of the output head.

\ours{} instead uses states from the ongoing verification pass and adds no transformer layers to predict outcomes. Its 4.7M learned parameters for Qwen3-8B (Table~\ref{tab:params}) are about 0.2\% of the size of the JetSpec++ adapter. Its speculative path runs one packed pass of the five-layer drafter, with an additional five-layer fallback pass only on a miss.

\section{Measurement Notes}\label{app:notes}
\paragraph{Correctness contract.}
In the H200 experiments with BF16 greedy decoding, predictions determine which draft proposals are prepared, not which tokens are emitted. We check token-for-token equality between Ours and the paired Sequential run for every measured prompt and repeat.

\paragraph{H200 timing protocol.} The one-H200 runs use batch size one, fixed-capacity CUDA graphs and a 2,048-token total context limit (prompt plus generated tokens). End-to-end time includes prefill, routing, synchronization and fallback, but excludes model loading, graph capture and warm-up. Warm-up proceeds in two stages. Before graph capture, we run two eager cycles on a single stream. Before timing each prompt, we run one complete untimed generation per method. We then take the median of three timed repeats for each prompt and method, synchronizing CUDA immediately before and after each repeat. Let $T_m$ denote the sum of these per-prompt times over the same set of prompts for method $m$. The raw speedup over Sequential is $T_{\mathrm{Seq.}}/T_{\mathrm{Ours}}$, the AR-normalized speedup is $R_m=100T_{\mathrm{AR}}/T_m$ (in percent), and the gain over Sequential is $R_{\mathrm{Ours}}-R_{\mathrm{Seq.}}$ (in percentage points). Within each one-H200 benchmark shard, the AR and Sequential baselines are measured once using this protocol and shared across all six HeadStart budgets, with the same verifier H200 used for every run of that shard.

\begin{table}[!t]
\centering
\footnotesize
\setlength{\tabcolsep}{2pt}
\begin{tabular*}{\linewidth}{@{\extracolsep{\fill}}lll rr@{}}\toprule
Target & Drafter & $B$ & \textbf{GSM8K} & \textbf{HumanEval}\\\midrule
4B & DFlash & 8 & 2.87 & 3.00\\
4B & DSpark & 8 & 2.72 & 2.44\\
8B & DFlash & 8 & 3.47 & 3.48\\
8B & DSpark & 8 & 3.96 & 3.78\\
14B & DFlash & 8 & 3.83 & 3.53\\
14B & DSpark & 8 & 3.88 & 3.39\\
\midrule
4B & DFlash & 16 & 3.12 & 2.56\\
\midrule
\multicolumn{3}{@{}l}{Mean} & 3.41 & 3.17\\\bottomrule
\end{tabular*}
\caption{\textbf{Verifier elongation on one H200} (\% increase in verifier-pass time relative to Sequential; 24 prompts per suite).}
\label{tab:elong}
\end{table}

\begin{table*}[!t]
\centering
\small
\setlength{\tabcolsep}{7pt}
\begin{tabular*}{\linewidth}{@{\extracolsep{\fill}}lll rr rr@{}}\toprule
Target & Drafter & $B$ & Verifier, Seq. & Verifier, Ours & Seq.\ draft & Fallback\\\midrule
4B & DFlash & 8 & 12.23 & 12.25 & 2.02 & 1.91\\
4B & DSpark & 8 & 12.16 & 12.17 & 2.30 & 2.22\\
8B & DFlash & 8 & 14.26 & 14.28 & 2.42 & 2.27\\
8B & DSpark & 8 & 14.30 & 14.31 & 2.68 & 2.55\\
14B & DFlash & 8 & 18.80 & 18.90 & 2.89 & 2.72\\
14B & DSpark & 8 & 18.66 & 18.76 & 3.12 & 2.98\\
\midrule
4B & DFlash & 16 & 12.59 & 12.60 & 2.08 & 2.07\\\bottomrule
\end{tabular*}
\caption{\textbf{Component times at the 8+4 budget, two-GPU configuration} (ms; mean of GSM8K, HumanEval and MATH-500, 10 prompts per suite). \emph{Fallback}: one fallback draft on a miss.}
\label{tab:twoprof}
\end{table*}

\begin{table*}[!t]
\centering
\footnotesize
\setlength{\tabcolsep}{5pt}
\resizebox{\linewidth}{!}{%
\begin{tabular}{@{}lllrrrrrrr@{}}\toprule
Target & Drafter & $B$ & GSM8K & HumanEval & MATH-500 & AIME25 & MBPP & LCB & MT-Bench\\\midrule
\grp{10}{One H200}
4B & DFlash & 8 & $+0.41$ & $-0.37$ & $+0.02$ & $+0.52$ & $+0.14$ & $+0.12$ & $+0.18$\\
4B & DSpark & 8 & $-0.56$ & $-0.43$ & $-0.90$ & $-0.76$ & $-0.72$ & $-1.02$ & $-0.57$\\
8B & DFlash & 8 & $-0.59$ & $-0.32$ & $-0.66$ & $-1.17$ & $-0.98$ & $-0.61$ & $-0.56$\\
8B & DSpark & 8 & $-1.09$ & $-0.87$ & $-1.34$ & $-1.42$ & $-1.39$ & $-0.99$ & $-1.12$\\
14B & DFlash & 8 & $-0.71$ & $-0.92$ & $-1.15$ & $-1.09$ & $-1.06$ & $-1.17$ & $-1.15$\\
14B & DSpark & 8 & $-0.69$ & $-0.66$ & $-0.95$ & $-0.64$ & $-1.09$ & $-0.61$ & $-0.86$\\
4B & DFlash & 16 & $-0.58$ & $-0.71$ & $-1.16$ & $-1.53$ & $-0.67$ & $-0.77$ & $-0.55$\\\addlinespace[1.5pt]
\grp{10}{Two H200s}
4B & DFlash & 8 & $-0.83$ & \rev{$-1.22$} & \rev{$-0.97$} & $-0.69$ & $-0.91$ & \rev{$-0.67$} & $-0.86$\\
4B & DSpark & 8 & $-1.39$ & \rev{$-1.24$} & \rev{$-1.50$} & $-1.72$ & $-1.70$ & $-1.94$ & $-1.82$\\
8B & DFlash & 8 & \rev{$-0.87$} & \rev{$-0.53$} & $-0.82$ & $-1.49$ & \rev{$-1.13$} & \rev{$-0.98$} & $-1.04$\\
8B & DSpark & 8 & \rev{$-1.34$} & \rev{$-1.31$} & $-1.36$ & $-1.46$ & \rev{$-1.97$} & \rev{$-1.49$} & $-1.75$\\
14B & DFlash & 8 & \rev{$-0.74$} & \rev{$-0.46$} & $-1.24$ & $-0.40$ & \rev{$-1.24$} & \rev{$-1.01$} & $-1.42$\\
14B & DSpark & 8 & \rev{$-1.21$} & \rev{$-1.32$} & $-1.52$ & $-0.72$ & \rev{$-1.21$} & \rev{$-0.95$} & $-1.36$\\
4B & DFlash & 16 & $-1.45$ & \rev{$-1.49$} & $-1.64$ & $-1.58$ & $-1.26$ & \rev{$-1.16$} & $-1.57$\\
\bottomrule
\end{tabular}%
}
\caption{\textbf{Relative change in acceptance length at a fixed 8+4 budget} (\%). $\Delta\tau=100(\tau_{\mathrm{Ours}}/\tau_{\mathrm{Seq.}}-1)$.}
\label{tab:delta-tau}
\end{table*}

\begin{table*}[!t]
\centering
\small
\setlength{\tabcolsep}{3pt}
\begin{tabular*}{\linewidth}{@{\extracolsep{\fill}}llrrrrrrr@{}}\toprule
& & \multicolumn{5}{c}{One H200} & \multicolumn{2}{c}{Two H200s}\\
\cmidrule(lr){3-7}\cmidrule(l){8-9}
& & \multicolumn{2}{c}{End-to-end speedup} & & \multicolumn{2}{c}{CUDA-event profile} & \multicolumn{2}{c}{End-to-end speedup}\\
\cmidrule(lr){3-4}\cmidrule(lr){6-7}\cmidrule(l){8-9}
Suite & Budget & vs.\ Seq. & vs.\ AR & Reuse (\%) & Spillover (\%) & Elongation (\%) & vs.\ Seq. & vs.\ AR\\\midrule
GSM8K & 4+4 & 1.036 & 4.82 & 56.19 & 0.00 & 3.3 & 1.065 & 5.07\\
 & 4+8 & 1.030 & 4.79 & 56.64 & 0.00 & 3.6 & 1.051 & 5.00\\
 & 8+4 & 1.045 & 4.86 & 69.91 & 0.00 & 3.7 & 1.074 & 5.11\\
 & 8+8 & 1.043 & 4.85 & 70.34 & 2.38 & 4.1 & 1.062 & 5.05\\
 & 12+4 & 1.050 & 4.88 & 76.82 & 1.64 & 4.1 & 1.074 & 5.11\\
 & 12+8 & 1.038 & 4.82 & 77.23 & 100.00 & 4.2 & 1.030 & 4.90\\
\midrule
HumanEval & 4+4 & 1.045 & 4.80 & 56.38 & 0.00 & 2.3 & 1.068 & 5.18\\
 & 4+8 & 1.034 & 4.75 & 57.02 & 0.25 & 2.9 & 1.057 & 5.13\\
 & 8+4 & 1.049 & 4.82 & 70.16 & 0.25 & 3.0 & 1.077 & 5.22\\
 & 8+8 & 1.046 & 4.81 & 70.79 & 16.73 & 3.2 & 1.070 & 5.19\\
 & 12+4 & 1.053 & 4.84 & 76.90 & 13.48 & 3.2 & 1.081 & 5.24\\
 & 12+8 & 1.042 & 4.79 & 77.49 & 100.00 & 3.4 & 1.037 & 5.03\\
\bottomrule\end{tabular*}
\caption{\textbf{Qwen3-8B and DFlash B16 on one and two H200s.} Budget denotes correction plus bonus branches. Speedups use sequential DFlash (Seq.) and autoregressive Qwen3-8B (AR) as baselines.}
\label{tab:8b-b16}
\end{table*}

\begin{table*}[!t]
\centering
\small
\setlength{\tabcolsep}{7pt}
\resizebox{\linewidth}{!}{%
\begin{tabular}{@{}lllcrrrrrrr@{}}\toprule
Target & Drafter & $B$ & Budget & GSM8K & HumanEval & MATH-500 & AIME25 & MBPP & LCB & MT-Bench\\\midrule
4B & DFlash & 8 & 4+4 & 1.092 & 1.085 & 1.098 & 1.097 & 1.093 & 1.080 & 1.062\\
 &  &  & 4+8 & 1.096 & 1.092 & 1.106 & 1.096 & 1.092 & 1.081 & 1.059\\
 &  &  & \textbf{8+4} & \textbf{1.103} & \textbf{1.099} & \textbf{1.109} & \textbf{1.102} & \textbf{1.100} & \textbf{1.089} & \textbf{1.059}\\
 &  &  & 8+8 & 1.103 & 1.097 & 1.110 & 1.104 & 1.102 & 1.090 & 1.076\\
 &  &  & 12+4 & 1.104 & 1.097 & 1.108 & 1.103 & 1.103 & 1.091 & 1.083\\
 &  &  & 12+8 & 1.102 & 1.093 & 1.102 & 1.107 & 1.099 & 1.091 & 1.075\\
\addlinespace[4pt]
4B & DSpark & 8 & 4+4 & 1.095 & 1.096 & 1.103 & 1.092 & 1.092 & 1.079 & 1.066\\
 &  &  & 4+8 & 1.097 & 1.097 & 1.103 & 1.086 & 1.092 & 1.072 & 1.069\\
 &  &  & 8+4 & 1.098 & 1.101 & 1.103 & 1.087 & 1.099 & 1.078 & 1.083\\
 &  &  & \textbf{8+8} & \textbf{1.102} & \textbf{1.098} & \textbf{1.100} & \textbf{1.079} & \textbf{1.100} & \textbf{1.071} & \textbf{1.079}\\
 &  &  & 12+4 & 1.101 & 1.099 & 1.099 & 1.078 & 1.100 & 1.073 & 1.082\\
 &  &  & 12+8 & 1.099 & 1.096 & 1.090 & 1.060 & 1.095 & 1.057 & 1.073\\
\addlinespace[4pt]
8B & DFlash & 8 & 4+4 & 1.096 & 1.099 & 1.108 & 1.100 & 1.090 & 1.088 & 1.071\\
 &  &  & 4+8 & 1.099 & 1.099 & 1.110 & 1.093 & 1.090 & 1.089 & 1.066\\
 &  &  & 8+4 & 1.104 & 1.102 & 1.113 & 1.098 & 1.098 & 1.095 & 1.080\\
 &  &  & 8+8 & 1.106 & 1.109 & 1.111 & 1.108 & 1.098 & 1.093 & 1.083\\
 &  &  & \textbf{12+4} & \textbf{1.105} & \textbf{1.111} & \textbf{1.111} & \textbf{1.108} & \textbf{1.101} & \textbf{1.095} & \textbf{1.090}\\
 &  &  & 12+8 & 1.107 & 1.109 & 1.114 & 1.107 & 1.099 & 1.096 & 1.090\\
\addlinespace[4pt]
8B & DSpark & 8 & 4+4 & 1.081 & 1.084 & 1.089 & 1.095 & 1.076 & 1.078 & 1.050\\
 &  &  & 4+8 & 1.086 & 1.087 & 1.091 & 1.096 & 1.081 & 1.075 & 1.055\\
 &  &  & 8+4 & 1.089 & 1.091 & 1.093 & 1.102 & 1.086 & 1.082 & 1.067\\
 &  &  & 8+8 & 1.093 & 1.093 & 1.098 & 1.100 & 1.087 & 1.086 & 1.069\\
 &  &  & 12+4 & 1.092 & 1.094 & 1.096 & 1.101 & 1.088 & 1.087 & 1.074\\
 &  &  & \textbf{12+8} & \textbf{1.094} & \textbf{1.093} & \textbf{1.099} & \textbf{1.100} & \textbf{1.094} & \textbf{1.084} & \textbf{1.073}\\
\addlinespace[4pt]
14B & DFlash & 8 & 4+4 & 1.076 & 1.068 & 1.077 & 1.074 & 1.069 & 1.051 & 1.046\\
 &  &  & 4+8 & 1.072 & 1.058 & 1.071 & 1.060 & 1.067 & 1.039 & 1.036\\
 &  &  & 8+4 & 1.075 & 1.063 & 1.072 & 1.063 & 1.072 & 1.045 & 1.047\\
 &  &  & \textbf{8+8} & \textbf{1.077} & \textbf{1.068} & \textbf{1.072} & \textbf{1.052} & \textbf{1.073} & \textbf{1.044} & \textbf{1.043}\\
 &  &  & 12+4 & 1.076 & 1.068 & 1.070 & 1.061 & 1.074 & 1.045 & 1.046\\
 &  &  & 12+8 & 1.062 & 1.051 & 1.047 & 1.022 & 1.057 & 1.020 & 1.033\\
\addlinespace[4pt]
14B & DSpark & 8 & 4+4 & 1.079 & 1.074 & 1.079 & 1.084 & 1.072 & 1.062 & 1.049\\
 &  &  & 4+8 & 1.079 & 1.069 & 1.073 & 1.080 & 1.071 & 1.057 & 1.044\\
 &  &  & 8+4 & 1.080 & 1.074 & 1.077 & 1.078 & 1.076 & 1.062 & 1.053\\
 &  &  & \textbf{8+8} & \textbf{1.081} & \textbf{1.073} & \textbf{1.077} & \textbf{1.075} & \textbf{1.076} & \textbf{1.055} & \textbf{1.054}\\
 &  &  & 12+4 & 1.080 & 1.074 & 1.075 & 1.046 & 1.077 & 1.056 & 1.062\\
 &  &  & 12+8 & 1.068 & 1.060 & 1.054 & 1.044 & 1.063 & 1.034 & 1.044\\
\addlinespace[4pt]
4B & DFlash & 16 & 4+4 & 1.088 & 1.086 & 1.094 & 1.094 & 1.086 & 1.075 & 1.056\\
 &  &  & 4+8 & 1.082 & 1.080 & 1.090 & 1.086 & 1.082 & 1.071 & 1.054\\
 &  &  & 8+4 & 1.094 & 1.094 & 1.099 & 1.095 & 1.095 & 1.083 & 1.071\\
 &  &  & 8+8 & 1.096 & 1.092 & 1.100 & 1.103 & 1.096 & 1.084 & 1.071\\
 &  &  & \textbf{12+4} & \textbf{1.100} & \textbf{1.096} & \textbf{1.101} & \textbf{1.105} & \textbf{1.099} & \textbf{1.088} & \textbf{1.078}\\
 &  &  & 12+8 & 1.089 & 1.090 & 1.087 & 1.081 & 1.088 & 1.073 & 1.067\\
\bottomrule\end{tabular}%
}
\caption{\textbf{End-to-end speedup over Sequential on one H200} ($\times$). Budget denotes $K_c+K_b$. LCB denotes LiveCodeBench.}
\label{tab:grid1}
\end{table*}

\paragraph{Two-GPU runs.} We use a 2,048-token total context limit. End-to-end time includes prefill, decoding, inter-GPU transfers and waits for candidate drafts.

\paragraph{JetSpec++ timing on H100s.}
We run each configuration once on the same tokenized prompts with batch size one, greedy decoding, EOS stopping, and a 2,048-token output cap. We compute decode throughput by dividing the total number of credited decode tokens by the total elapsed decode time, excluding the first round of each request. Timing excludes prefill, model loading, and graph capture.

JetSpec++ Fast J1-R1 performs one refinement pass and one context refresh. Both the cap-4 and cap-12 configurations use 16-row CUDA graphs, allowing up to 4 and 12 live proposals per regular round, respectively. On two H100s, the verifier and drafter run on separate devices. On one H100, we evaluate \ours{} at block sizes 8 and 16, using a layer-29 tap and an $8+4$ branch budget for both.

\paragraph{JetSpec++ branch-cap comparison.}
Raising the branch cap from 4 to 12 slightly increases reuse but lowers decode throughput on both suites and both GPU configurations (Table~\ref{tab:jet-caps}). We therefore compare \ours{} with four-branch JetSpec++ on one H100 in Table~\ref{tab:jet-h100}.

\section{Verifier Elongation and Acceptance Length}\label{app:delta-tau}
Table~\ref{tab:elong} shows how much longer the verifier takes when drafting runs concurrently on one H200. We measure this increase relative to Sequential at the deployed budget. Table~\ref{tab:twoprof} gives separate timings for verification and drafting on two H200s. To compare proposal quality independently of latency and budget selection, Table~\ref{tab:delta-tau} reports the relative change in tokens produced per verification cycle at a common $K_c+K_b=8+4$ budget for both device configurations. For $\tau$, we count all recorded cycles after prefill. Each change is relative to the paired Sequential run.

\begin{table*}[!t]
\centering
\small
\setlength{\tabcolsep}{7pt}
\resizebox{\linewidth}{!}{%
\begin{tabular}{@{}lllcrrrrrrr@{}}\toprule
Target & Drafter & $B$ & Budget & GSM8K & HumanEval & MATH-500 & AIME25 & MBPP & LCB & MT-Bench\\\midrule
4B & DFlash & 8 & 4+4 & 1.112 & \rev{1.106} & \rev{1.123} & 1.127 & 1.112 & \rev{1.094} & 1.079\\
 &  &  & 4+8 & 1.114 & \rev{1.108} & \rev{1.127} & 1.130 & 1.112 & \rev{1.098} & 1.078\\
 &  &  & 8+4 & 1.120 & \rev{1.113} & \rev{1.129} & 1.133 & 1.120 & 1.102 & 1.093\\
 &  &  & 8+8 & 1.122 & \rev{1.115} & \rev{1.132} & 1.138 & 1.121 & \rev{1.104} & 1.090\\
 &  &  & 12+4 & 1.122 & \rev{1.115} & \rev{1.130} & 1.135 & 1.123 & \rev{1.104} & 1.096\\
 &  &  & \textbf{12+8} & \textbf{1.124} & \rev{\textbf{1.117}} & \rev{\textbf{1.133}} & \textbf{1.141} & \textbf{1.124} & \rev{\textbf{1.106}} & \textbf{1.095}\\
\addlinespace[4pt]
4B & DSpark & 8 & 4+4 & 1.115 & 1.111 & \rev{1.126} & 1.115 & 1.107 & 1.092 & 1.071\\
 &  &  & 4+8 & 1.121 & \rev{1.115} & \rev{1.131} & 1.121 & 1.108 & 1.096 & 1.072\\
 &  &  & 8+4 & 1.122 & 1.122 & \rev{1.134} & 1.122 & 1.116 & 1.102 & 1.086\\
 &  &  & 8+8 & 1.128 & 1.125 & \rev{1.138} & 1.127 & 1.118 & 1.103 & 1.086\\
 &  &  & 12+4 & 1.124 & 1.125 & \rev{1.135} & 1.124 & 1.121 & 1.104 & 1.092\\
 &  &  & \textbf{12+8} & \textbf{1.130} & \textbf{1.129} & \rev{\textbf{1.141}} & \textbf{1.137} & \textbf{1.123} & \textbf{1.107} & \textbf{1.094}\\
\addlinespace[4pt]
8B & DFlash & 8 & 4+4 & \rev{1.115} & \rev{1.109} & 1.126 & 1.116 & \rev{1.108} & \rev{1.094} & 1.079\\
 &  &  & 4+8 & 1.117 & \rev{1.112} & 1.129 & 1.108 & \rev{1.108} & \rev{1.095} & 1.083\\
 &  &  & 8+4 & 1.123 & \rev{1.121} & 1.133 & 1.119 & \rev{1.117} & \rev{1.103} & 1.092\\
 &  &  & 8+8 & 1.126 & \rev{1.123} & 1.136 & 1.117 & 1.117 & \rev{1.104} & 1.092\\
 &  &  & 12+4 & 1.126 & \rev{1.123} & 1.135 & 1.122 & \rev{1.121} & \rev{1.106} & 1.108\\
 &  &  & \textbf{12+8} & \textbf{1.128} & \rev{\textbf{1.126}} & \textbf{1.137} & \textbf{1.122} & \textbf{1.122} & \rev{\textbf{1.107}} & \textbf{1.102}\\
\addlinespace[4pt]
8B & DSpark & 8 & 4+4 & \rev{1.118} & \rev{1.106} & 1.126 & 1.120 & 1.099 & \rev{1.089} & 1.071\\
 &  &  & 4+8 & \rev{1.122} & \rev{1.109} & 1.130 & 1.118 & 1.101 & \rev{1.089} & 1.074\\
 &  &  & 8+4 & \rev{1.127} & \rev{1.117} & 1.134 & 1.128 & \rev{1.110} & \rev{1.098} & 1.083\\
 &  &  & 8+8 & \rev{1.130} & \rev{1.120} & 1.139 & 1.130 & \rev{1.112} & 1.099 & 1.083\\
 &  &  & 12+4 & \rev{1.128} & \rev{1.119} & 1.137 & 1.132 & \rev{1.115} & \rev{1.101} & 1.091\\
 &  &  & \textbf{12+8} & \rev{\textbf{1.133}} & \rev{\textbf{1.124}} & \textbf{1.141} & \textbf{1.134} & \rev{\textbf{1.118}} & \rev{\textbf{1.102}} & \textbf{1.089}\\
\addlinespace[4pt]
14B & DFlash & 8 & 4+4 & 1.106 & \rev{1.100} & 1.108 & 1.113 & \rev{1.092} & \rev{1.084} & 1.069\\
 &  &  & 4+8 & 1.108 & \rev{1.101} & 1.110 & 1.113 & \rev{1.092} & \rev{1.084} & 1.072\\
 &  &  & 8+4 & 1.112 & \rev{1.108} & 1.113 & 1.119 & \rev{1.099} & \rev{1.092} & 1.080\\
 &  &  & 8+8 & 1.114 & \rev{1.109} & 1.115 & 1.124 & \rev{1.100} & \rev{1.092} & 1.080\\
 &  &  & \rev{12+4} & \rev{1.113} & \rev{1.111} & \rev{1.114} & \rev{1.123} & \rev{1.101} & \rev{1.094} & \rev{1.087}\\
 &  &  & \rev{\textbf{12+8}} & \rev{\textbf{1.115}} & \rev{\textbf{1.112}} & \rev{\textbf{1.116}} & \rev{\textbf{1.123}} & \rev{\textbf{1.101}} & \rev{\textbf{1.094}} & \rev{\textbf{1.085}}\\
\addlinespace[4pt]
14B & DSpark & 8 & 4+4 & 1.107 & 1.098 & 1.111 & 1.117 & \rev{1.099} & \rev{1.089} & 1.062\\
 &  &  & 4+8 & 1.111 & \rev{1.101} & 1.115 & 1.118 & \rev{1.101} & \rev{1.091} & 1.066\\
 &  &  & 8+4 & \rev{1.113} & \rev{1.107} & 1.117 & 1.122 & \rev{1.109} & \rev{1.097} & 1.074\\
 &  &  & 8+8 & \rev{1.117} & \rev{1.108} & 1.121 & 1.127 & \rev{1.110} & \rev{1.098} & 1.068\\
 &  &  & 12+4 & \rev{1.114} & \rev{1.108} & 1.118 & 1.129 & \rev{1.111} & \rev{1.099} & 1.083\\
 &  &  & \textbf{12+8} & \rev{\textbf{1.118}} & \rev{\textbf{1.111}} & \textbf{1.122} & \textbf{1.133} & \rev{\textbf{1.114}} & \rev{\textbf{1.101}} & \textbf{1.081}\\
\addlinespace[4pt]
4B & DFlash & 16 & 4+4 & 1.094 & \rev{1.093} & 1.106 & 1.099 & 1.098 & \rev{1.085} & 1.062\\
 &  &  & 4+8 & 1.093 & \rev{1.092} & 1.105 & 1.098 & 1.094 & \rev{1.084} & 1.065\\
 &  &  & 8+4 & 1.105 & \rev{1.105} & 1.113 & 1.110 & 1.107 & \rev{1.096} & 1.075\\
 &  &  & 8+8 & 1.104 & \rev{1.104} & 1.113 & 1.111 & 1.103 & \rev{1.095} & 1.073\\
 &  &  & \textbf{12+4} & \textbf{1.108} & \textbf{1.108} & \textbf{1.115} & \textbf{1.113} & \textbf{1.106} & \rev{\textbf{1.098}} & \textbf{1.080}\\
 &  &  & 12+8 & 1.080 & \rev{1.068} & 1.084 & 1.084 & 1.074 & \rev{1.061} & 1.048\\
\bottomrule\end{tabular}%
}
\caption{\textbf{End-to-end speedup over Sequential on two H200s} ($\times$). Budget denotes $K_c+K_b$. LCB denotes LiveCodeBench.}
\label{tab:grid2}
\end{table*}

\section{Qwen3-8B with DFlash at Block Size~16}\label{app:8b-b16}
Table~\ref{tab:8b-b16} compares six correction and bonus branch budgets on one H200. End-to-end speedups compare summed request times on matched outputs for GSM8K and HumanEval. Reuse is the percentage of cycles that use a prepared draft. We measure spillover and verifier elongation in separate CUDA-event runs for each suite. Spillover is the percentage of profiled cycles in which drafting finishes after verification. Elongation is the percentage increase in mean verifier time per cycle relative to sequential DFlash on the same node. The accepted length $\tau$ changes by -1.09\% for GSM8K and -0.06\% for HumanEval at budget 8+4.

DFlash B16 selects branches using the target model's H29 hidden state
in all configurations. The choice of target features for the drafter's
KV cache depends on GPU placement. On one H100
(Table~\ref{tab:jet-h100}) or one H200 (Table~\ref{tab:8b-b16}),
the final two drafter layers use H34 as their deepest target feature
for computing keys and values. On two
H200s, every drafter layer uses H31 as its deepest target feature.

\section{Speedup across Branch Budgets}\label{app:budgets}
Tables~\ref{tab:grid1} and~\ref{tab:grid2} report end-to-end speedup over Sequential for each budget. Bold rows identify the budgets used in Table~\ref{tab:seven}.

\end{document}